\pdfoutput=1
\documentclass{article}
\PassOptionsToPackage{numbers}{natbib}   %
\usepackage[preprint]{icwm}

\usepackage[utf8]{inputenc} %
\usepackage[T1]{fontenc}    %
\usepackage{courier}        %
\usepackage{graphicx}
\usepackage{amsmath,amssymb}
\usepackage{capt-of}        %
\usepackage{hyperref}       %
\usepackage{url}            %
\usepackage{booktabs}       %
\usepackage{amsfonts}       %
\usepackage{nicefrac}       %
\usepackage{microtype}      %
\usepackage{xcolor}         %

\newcommand{\gain}[1]{\rlap{\,{\scriptsize\bfseries\textcolor{green!50!black}{(#1)}}}}

\begin{document}

\title{CLoSe-WAM: \textbf{C}losed-\textbf{Lo}op \textbf{Se}lf-Correction for World-Action Driving Models}

\author{%
  Fengcheng Yu\textsuperscript{1}, Dhruv Parikh\textsuperscript{1}, Thang Vu\textsuperscript{2}, Maulik Bhatt\textsuperscript{2},\\
  \bfseries Yu Zeng\textsuperscript{3}, Junjie Ye\textsuperscript{1}, Igor Vasiljevic\textsuperscript{3}, Rowan Thomas McAllister\textsuperscript{3},\\
  \bfseries Charles C Ochoa\textsuperscript{3}, Yue Wang\textsuperscript{1\dag}, Vitor Campagnolo Guizilini\textsuperscript{3\dag}\\[3pt]
  \textsuperscript{1}University of Southern California \quad \textsuperscript{2}Woven by Toyota \quad \textsuperscript{3}Toyota Research Institute\\
  \textsuperscript{\dag}Equal advising \qquad Project Website\enspace \href{https://ffengc.github.io/CLoSe-WAM/}{\texttt{ffengc.github.io/CLoSe-WAM/}}%
}

\maketitle

\begin{center}
    \includegraphics[width=\textwidth]{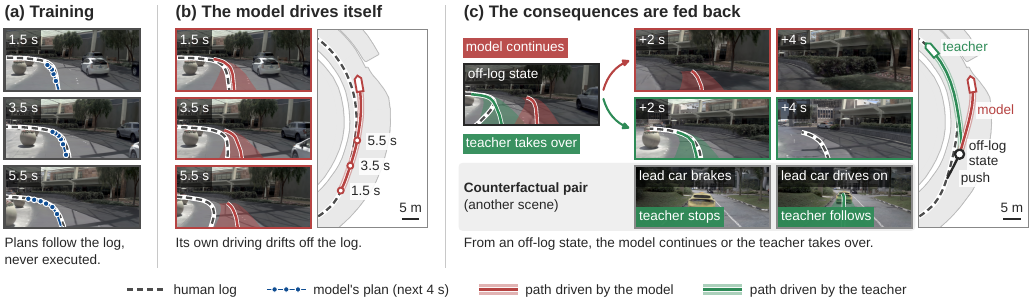}
    \captionof{figure}{A world-action model trained on human logs is never corrected by the consequences of its own behavior. (a) Along a logged human trajectory, the plans of the model (dots) follow the log but are never executed. (b) When the same model drives the scene by itself, the path it actually drives (ribbon) leaves the logged path. (c) Closed-loop self-correction feeds these consequences back. From an off-log state, reached here in a separate run with a lateral push of about 1.2\,m, either the model continues by itself or a privileged teacher takes over and returns to the log, and the teacher's recovery supervises the model. A counterfactual pair, shown for another scene, differs only in the behavior of the lead car. All frames are rendered in a simulator reconstructed from real driving data, and all curves are recorded trajectories projected into the images and onto the map.}
    \label{fig:motivation}
\end{center}

\begin{abstract}
Driving world-action models (WAMs) jointly generate future video and vehicle trajectories. A WAM trained on human driving logs sees the outcomes of the driver's actions but receives no feedback on its own plans. We introduce CLoSe-WAM, which uses closed-loop self-correction to improve both the plans it generates and how closely the vehicle follows them. During training, the WAM drives in scenes reconstructed from real logs until a privileged teacher takes over. This slow loop trains the WAM on both the teacher's recovery trajectory and the video rendered along it. In a second round, we train on counterfactual pairs of drives through the same scene. For example, the teacher demonstrates how to respond both when a lead vehicle brakes and when it keeps moving. At deployment, the fast loop compares requested turns with measured heading changes and increases the lateral displacement of the next plan when the vehicle consistently turns less than requested. This calibration requires neither retraining nor a controller model. On the NavSafe closed-loop benchmark, our 16B model achieves a mean driving score of 75.8 across three evaluation seeds, setting a new state of the art for both world-action models and end-to-end planners.

\end{abstract}

\section{Introduction}
\label{sec:intro}

Given observations from a human driving log, a driving world-action model (WAM) can predict waypoints that closely follow the driver's path. When the same model takes control in the same scene, the vehicle can drift off that path (Fig.~\ref{fig:motivation}). WAMs jointly generate a driving plan and future video from a short observation history~\cite{parikh2026physwamphysicallyconsistentworld,zhao2026simwamsimpleworldaction,liu2026universe,zhang2025epona,li2026drivevla,liu2026driveva}. Open-loop training pairs the driver's trajectory with the camera frames recorded along it. Whatever plan the model proposes, the next observation still comes from the recorded drive.

In a log, waypoints record where the vehicle went. At deployment, predicted waypoints guide a tracking controller. A car can run wide on a bend because the WAM plans too shallow a turn or the controller completes only part of a well-chosen turn before the next replan. Either error can take the vehicle to a state for which the log provides no recovery demonstration~\cite{ross2011reduction}. A log that shows a driver slowing behind a braking lead car cannot show what the driver would have done had that car kept going. The WAM can therefore fit the deceleration using road context alone~\cite{de2019causal}.

We introduce \emph{closed-loop self-correction} (CLoSe) for driving WAMs. Our model, CLoSe-WAM, learns recovery plans in simulation and corrects for tracking errors at deployment. Previous works used simulation to synthesize recoveries around logged paths~\cite{tian2026simscale} and to render futures for high-reward candidate plans~\cite{jing2026simvta}. In our \emph{slow loop}, the WAM drives in reconstructed scenes until a privileged teacher takes over. The teacher drives back toward the logged route, and we train the WAM on that trajectory and the camera frames rendered along it.

In a second training round, we vary one vehicle's behavior in the same scene. For example, the lead vehicle brakes in one drive and continues normally in its twin. After braking begins, we pair observations at the same simulation time and train on the teacher's response in each drive. A WAM that brakes on the basis of road layout alone would also slow down unnecessarily in the twin.

At deployment, the \emph{fast loop} compares recent waypoint commands with measured heading changes to estimate how much of each requested turn the vehicle completes. When turns consistently fall short, it increases the lateral displacement of the next plan. This calibration requires neither retraining nor a controller model.

Across three evaluation seeds on the NavSafe closed-loop benchmark~\cite{bao2026navsafeinftybenchmarkingclosedloopdriving}, CLoSe-WAM averages a driving score of 71.0 with 4B parameters and 75.8 with 16B. The 16B model has the highest driving score in Table~\ref{tab:main}. In a single-seed ablation of the 4B model, execution calibration improves the driving score by 4.0 points before slow-loop training and by 14.3 points after both rounds. We make three contributions.

\begin{enumerate}
  \item We train the WAM to recover when it drifts from the logged path. Each demonstration pairs the teacher's recovery trajectory with the video rendered along it.
  \item We construct counterfactual event pairs by changing one vehicle's behavior across two drives through the same scene. The teacher's responses show when to slow down and when to continue.
  \item We introduce training-free execution calibration for waypoint planners. It compares recent turn commands with measured heading changes and rescales the next plan's lateral coordinates to compensate for incomplete turns.
\end{enumerate}

\section{Related Work}
\label{sec:related}

\noindent \textbf{World-action models.} Driving WAMs jointly model vehicle trajectories and future observations~\cite{zhang2025epona,li2026drivevla,liu2026driveva,zhou2026drivedreamer,shi2026drivewam,liu2026universe,parikh2026physwamphysicallyconsistentworld}. SimWAM trains a video expert alongside an action expert and predicts trajectories without generating future frames at inference~\cite{zhao2026simwamsimpleworldaction}. Recent work also uses visual targets during post-training. SimVTA samples candidate driving trajectories and renders future video for high-reward candidates~\cite{jing2026simvta}. In manipulation, LoopWAM retains video supervision on failed deployment rollouts~\cite{guo2026loopwam}, while WAM-OPD queries a teacher for video and action predictions on histories collected by the student~\cite{yang2026wamopd}. In CLoSe-WAM, the teacher takes over the simulated vehicle at the handover state. The path it drives and the camera frames rendered along that path provide both targets for recovery.

\noindent \textbf{Recovery and traffic interactions.} Perturbations around logged trajectories can yield recovery demonstrations before training~\cite{bansal2019chauffeurnet,tian2026simscale}. Interactive imitation learning obtains supervision at states visited by the current policy~\cite{ross2011reduction}. In driving, RoaD collects expert-guided rollouts~\cite{garcia2026road}, OPTED queries a privileged teacher~\cite{da2026opted}, and other approaches optimize the policy using rollout rewards~\cite{gao2026rad,lin2026roxdrive,li2026world}. These driving objectives focus on the action or plan. Traffic interactions pose a related problem. Several cues in a recorded scene can predict the same expert action~\cite{de2019causal}. Simulated hazards supply additional training cases~\cite{hanselmann2022king,zhang2023cat,li2026world}. CF-Driver augments imitation learning with modified traffic states that are labeled by an expert~\cite{samadi2025gooddata}, and counterfactual edits can also be used to diagnose driving policies~\cite{yang2026beyond}. CLoSe-WAM adds video targets to the teacher's recovery. For traffic events, it pairs every event scene with a twin scene that differs only in the behavior of one vehicle, and the teacher drives both in closed loop.

\noindent \textbf{Plan execution.} A waypoint planner relies on a downstream controller to turn its predicted path into vehicle motion~\cite{wu2022trajectory}. ExecutionBridge uses examples of planned and executed motion to adapt the latent rollout used to evaluate a candidate plan~\cite{zhao2026plans}. Endpoint-constrained optimization refines intermediate waypoints while preserving the predicted endpoint~\cite{zhang2026guiding}. In manipulation, APEX adapts commands online using low-level state feedback~\cite{zhao2026apex}. We estimate the fraction of the requested turn the vehicle completes from the waypoint commands sent to the controller and the measured heading changes. This estimate sets the lateral scaling of the next plan.

\section{Method}
\label{sec:method}

CLoSe-WAM starts from a base WAM, a driving world-action model $\pi_\theta$ trained on human logs~\cite{nvidia2026cosmos}. At each replanning step $t$, the input $o_t$ contains recent front-camera frames, the ego state, and a navigation command. In one denoising process the model generates a plan $\tau_t$ and a predicted future video $v_t$. The plan is a sequence of waypoints over the next four seconds, expressed in the current ego frame.

\begin{figure}[t]
  \centering
  \includegraphics[width=\textwidth]{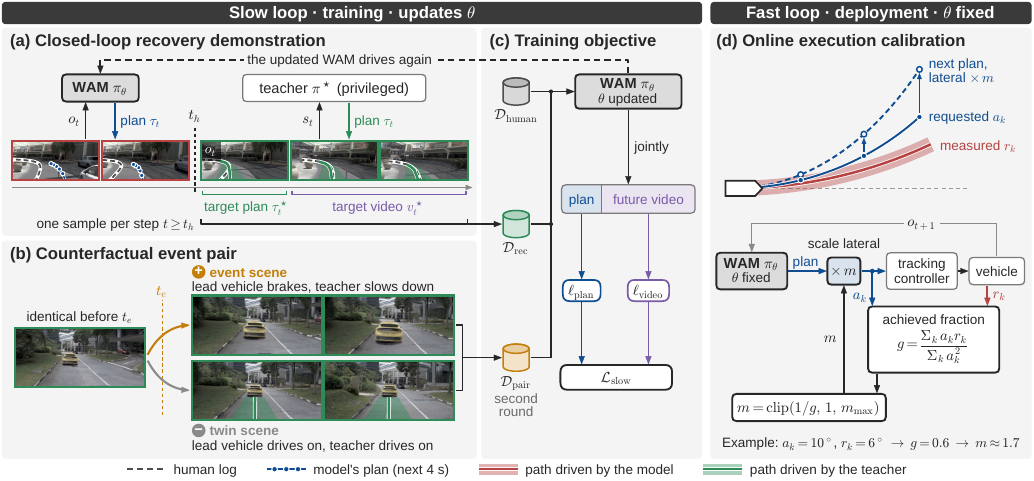}
  \caption{CLoSe-WAM uses driving feedback during training (slow loop, a--c) and deployment (fast loop, d). (a) A teacher takes over and demonstrates a recovery. (b) Changing one vehicle's behavior creates an event scene and its twin. (c) Every sample supervises the plan and the future video, and the pairs are added in the second round. (d) The fast loop compares the turns requested and completed in previous intervals, then rescales the lateral coordinates of the next plan.}
  \label{fig:overview}
\end{figure}

Closed-loop self-correction (CLoSe) uses feedback from the WAM's own driving at two time scales (Fig.~\ref{fig:overview}). The slow loop corrects the plan itself, and the fast loop corrects its execution. During training, the slow loop updates the parameters $\theta$ in two rounds. In each round, we jointly supervise the plan and future video. We first train the WAM on recovery demonstrations from a privileged teacher (Sec.~\ref{sec:takeover}). We collect paired traffic drives only after this update. When the teacher takes over, it can then demonstrate how to respond to traffic from a state reached by the recovery-trained WAM (Sec.~\ref{sec:pairs}). During deployment, $\theta$ stays fixed, and the fast loop uses the vehicle's measured motion to adjust the next plan before it is sent to the controller (Sec.~\ref{sec:calibration}).

\subsection{Slow Loop: Closed-Loop Recovery Demonstrations}
\label{sec:takeover}

A WAM trained on human logs is supervised only at the states the human visited. The slow loop adds demonstrations at the states the WAM reaches when it drives by itself.

\noindent \textbf{Collecting demonstrations.} We use a simulator reconstructed from the training logs~\cite{li2026world}. It can render the camera view from a new ego pose when the vehicle leaves the logged path. In some episodes, the WAM drives for one to three seconds before a privileged teacher $\pi^\star$ takes over. With $t_h$ denoting the handover step, the waypoint plan proposed at step $t$ is
\begin{equation}
\tau_t =
\begin{cases}
\pi_\theta(o_t), & t < t_h \quad \text{(WAM drives)},\\
\pi^\star(s_t), & t \ge t_h \quad \text{(teacher drives)},
\end{cases}
\label{eq:rollout}
\end{equation}
where $\pi_\theta(o_t)$ stands for the plan generated by the WAM and $s_t$ is the privileged simulator state. At each step, the simulator moves the vehicle directly to the first waypoint of $\tau_t$ and renders the next observation, so the training rollouts use exact waypoint execution. Each episode covers seven seconds of driving, so the teacher drives for about five seconds after a handover. The WAM's rollout and the episode are kept this short so that the vehicle stays within the region where the reconstruction can render reliable views. To cover larger deviations, in selected episodes we shift or rotate the WAM's plans before they are executed, which induces a lateral displacement of about one meter or a heading offset of a few degrees. Episodes driven entirely by the teacher ($t_h=0$) also provide examples of undisturbed driving.

\noindent \textbf{Teacher and targets.} The teacher is a rule-based planner with access to the ego pose and the human driver's logged route and speed. It steers toward a point ahead on the route using pure pursuit~\cite{coulter1992implementation}. Its target speed is the logged speed plus a correction proportional to how far the vehicle trails the logged position along the route at that time. It rolls out its plan with a kinematic vehicle model and replans at each step.

Every step at or after the handover yields a training sample $(o_t,\tau^\star_t,v^\star_t)$, provided that at least four seconds of the episode remain to form its target. When the WAM drives first, the observation history at handover comes from its own rollout. To form the target plan $\tau^\star_t$, we record the positions the vehicle reaches over the next four seconds as the teacher replans and express them in the ego frame at step $t$. The target video $v^\star_t$ contains the camera frames rendered along that same path. Collecting these samples over all episodes gives the closed-loop recovery demonstrations
\begin{equation}
\mathcal{D}_{\mathrm{rec}} = \big\{\, (o_t,\, \tau^\star_t,\, v^\star_t) \;:\; t \ge t_h \,\big\}.
\label{eq:drec}
\end{equation}
The first training round mixes these samples with the original human driving data, $\mathcal{D}_{\mathrm{human}}$.

Each demonstration supervises both outputs of the WAM. The simulator renders the camera frames along the trajectory the teacher executes, providing a video target for the recovery. The plan and the future video are generated jointly, so the WAM is taught how to drive from the handover state and how the view ahead changes when it drives that way.

\subsection{Slow Loop: Training on Counterfactual Event Pairs}
\label{sec:pairs}

The closed-loop recovery demonstrations teach the WAM to return to the route, but they do not teach it to respond to other road users. A log contains each scene only once. When the driver slows down behind a braking lead vehicle, the log does not show how the driver would have continued had that vehicle kept its speed, so the WAM can fit the deceleration using other cues in the scene~\cite{de2019causal}. The second round of the slow loop therefore trains on pairs of drives.

\noindent \textbf{Paired drives.} We start two drives in the same reconstructed scene and change the scripted behavior of one vehicle. Let $t_e$ denote the step at which the behavior changes. The motion of this vehicle is identical in both drives before $t_e$. In the event scene, a lead vehicle brakes to a stop, a vehicle in an adjacent lane cuts in, or a stopped vehicle pulls out from the roadside. In the twin scene, the selected vehicle continues its original behavior. In the braking case, the lead vehicle drives on. This intervention can change how the ego vehicle responds, so its speed, pose, and camera history can diverge across the two drives after $t_e$.

We collect these drives as in Sec.~\ref{sec:takeover}, without perturbing the ego waypoints. Each episode in this round covers 9.5 seconds of driving. In some episodes the teacher drives throughout. In the others, the WAM from the first round drives until one to two seconds after $t_e$ before the teacher takes over, so that the handover states include those in which the WAM has not responded to the event. In these scenes the teacher also observes the current positions and speeds of other vehicles. It maintains stopping distance behind the vehicle in its lane and extrapolates the selected vehicle's motion to judge whether it will enter that lane. The teacher has no access to the future event script. It therefore slows down in the event scene only after the behavior has changed, and it drives on in the twin scene.

\noindent \textbf{Training samples.} A step $t$ of a drive becomes a training sample only if two conditions hold. First, $t \ge t_h$, so that the target is driven entirely by the teacher, as in Eq.~\eqref{eq:drec}. Second, $t > t_e$, which leaves at least one replanning interval for the changed behavior to appear in the observation history. Pairing an earlier history with a future that already contains braking would ask the WAM to anticipate an event that it cannot yet observe. In episodes with a delayed handover, the steps between $t_e$ and $t_h$, in which the WAM is still driving, are therefore not used. The event scene and its twin are driven with the same handover step, and we match their samples by simulation time. Each pair in $\mathcal{D}_{\mathrm{pair}}$ consists of an event sample $(o^{+},\tau^{+},v^{+})$ and its twin sample $(o^{-},\tau^{-},v^{-})$, where the superscripts $+$ and $-$ mark the event scene and the twin scene.

\noindent \textbf{Role of the twin scene.} The two drives of a pair take place in the same reconstructed scene, and the only scripted difference between them is the behavior of the selected vehicle from $t_e$ on. The twin scene is therefore the counterfactual of the event scene. On its own, an event sample does not reveal why the teacher slows down, and a WAM trained on such samples can learn to slow down whenever a similar scene appears. The twin sample shows almost the same scene with a different target, in which the teacher drives on. A WAM that slows down whenever such a scene appears therefore cannot fit both samples. Sec.~\ref{sec:exp-pairs} tests this role by training on the event scenes without their twin scenes.

\noindent \textbf{Training objective.} Let $\mathcal{D}=\mathcal{D}_{\mathrm{human}}\cup\mathcal{D}_{\mathrm{rec}}\cup\mathcal{D}_{\mathrm{pair}}$, where the two samples of each pair count as individual samples. The objective of the second round is
\begin{equation}
\mathcal{L}_{\mathrm{slow}} = \mathbb{E}_{(o,\tau,v) \sim \mathcal{D}} \big[\, \ell_{\mathrm{plan}}(o,\tau) + \ell_{\mathrm{video}}(o,v) \,\big],
\label{eq:slow}
\end{equation}
where $\ell_{\mathrm{plan}}$ and $\ell_{\mathrm{video}}$ are the original flow-matching losses of the WAM~\cite{lipman2023flow} on the plan and on the future video. Every sample of a pair therefore supervises both outputs, as in Sec.~\ref{sec:takeover}. Simulated drives make up a fixed fraction of the training samples. The first round uses the same objective with $\mathcal{D}_{\mathrm{human}}$ and $\mathcal{D}_{\mathrm{rec}}$ only.

\subsection{Fast Loop: Online Execution Calibration}
\label{sec:calibration}

The slow loop teaches the WAM the motion that the vehicle should perform. During data collection the vehicle moves exactly to the commanded waypoint, so this motion contains no effect of a controller. At deployment, the plan serves as a reference for a tracking controller, which may complete only part of the requested turn within one replanning interval. The WAM then replans from the new observation $o_{t+1}$, and the next plan is again only partly completed. For example, if each plan requests a turn of $10^\circ$ over the next interval and the vehicle turns only $6^\circ$, the vehicle gradually drifts to the outside of a curve. The fast loop estimates this shortfall during the drive and compensates for it at each replanning step.

\noindent \textbf{Requested and measured turning.} For each completed replanning interval $k$, we take the plan that was actually sent to the controller at the start of the interval, including any scaling already applied. We measure the bearing to the second waypoint $(x_2,y_2)$ from the vehicle's forward axis. With $x$ forward and $y$ to the left, this bearing is $a_k=\operatorname{atan2}(y_2,x_2)$. Waypoints are spaced one replanning interval apart. On an arc of constant curvature driven at constant speed, the second waypoint lies two intervals ahead, and its bearing is half the heading change over those two intervals. It therefore equals the heading change requested over the first interval. On a general path we use this bearing as a proxy for the requested turn. The measured turn $r_k$ is the signed change in vehicle heading over that interval.

\noindent \textbf{Estimating the response to turn commands.} We model the measured heading change as $r_k \approx g\,a_k$, where the achieved fraction $g$ is the fraction of the requested turn the vehicle completes. We fit $g$ by least squares over the last $K$ valid intervals,
\begin{equation}
g = \frac{\sum_{k} a_k\, r_k}{\sum_{k} a_k^{2}},
\label{eq:gain}
\end{equation}
where $k$ runs over these intervals. An interval with a near-zero requested turn carries no information about $g$ and is not valid. The fitted value is bounded below by a positive constant. The estimate starts at an initial value $g_0$ and keeps its value when no new valid interval arrives. Using the command actually sent to the controller accounts for any scaling already applied.

\noindent \textbf{Calibrating the next plan.} Before the new plan is sent to the controller, the lateral coordinate $y$ of every waypoint is multiplied by
\begin{equation}
m = \operatorname{clip}\big(1/g,\; 1,\; m_{\max}\big),
\label{eq:scale}
\end{equation}
and the longitudinal coordinates are left unchanged. For small bearings, this increases the requested turn by approximately the factor $m$. The vehicle completes the fraction $g$ of it, which brings its turn back to what the WAM originally planned. In the example above, $g=0.6$ and $m\approx1.7$. The lower limit leaves the plan unchanged when $g\ge1$, and $m_{\max}$ limits the amplification when the estimate is wrong. The calibration can only strengthen a turn that is already present in the plan. Whether the plan itself is appropriate is the task of the slow loop. The calibration uses only the plans sent to the controller and the measured heading, so another planner with the same waypoint interface can use it without retraining.

The values of $K$, $m_{\max}$, $g_0$, and the thresholds, together with the training settings, are given in Sec.~\ref{sec:setup}.

\begin{table}[t]
  \centering
  \caption{Closed-loop results on NavSafe. All metrics follow the benchmark and are averaged over three seeds; $\dagger$ denotes a single seed. We apply CLoSe-WAM to two base WAMs with 4B and 16B parameters; the gain over each base WAM is given in parentheses.}
  \label{tab:main}
  \fontsize{8}{9.5}\selectfont
  \setlength{\tabcolsep}{3.5pt}
  \begin{tabular}{@{}llc@{\hspace{29pt}}cccccc@{}}
    \toprule
    Method & Venue & DS\,$\uparrow$ & DE\,$\uparrow$ & Comf.\,$\uparrow$ & TC\,$\uparrow$ & VRUC\,$\uparrow$ & TV\,$\uparrow$ & TI\,$\uparrow$ \\
    \midrule
    \multicolumn{9}{l}{\textit{End-to-end planners}} \\
    LTF~\cite{dauner2024navsim} & NeurIPS 2024 & 53.04 & 163.71 & \textbf{97.81} & 31.67 & 25.00 & 28.48 & 15.56 \\
    DiffusionDrive~\cite{liao2025diffusiondrive} & CVPR 2025 & 44.77 & 165.08 & 97.68 & 21.33 & 11.67 & 23.64 & 22.22 \\
    DrivoR~\cite{kirby2026driving} & CVPR 2026 & 64.74 & 188.02 & 87.92 & 58.67 & 31.67 & 52.42 & 43.33 \\
    SparseDriveV2~\cite{sun2026sparsedrivev2} & ECCV 2026 & 65.26 & 167.99 & 93.41 & 54.00 & 43.33 & 48.18 & 41.11 \\
    MTDrive-mtGRPO~\cite{li2026mtdrive} & arXiv 2026 & 55.86 & \textbf{277.62} & 93.94 & 40.33 & 16.67 & 46.36 & \textbf{52.22} \\
    GTRS-Dense-V2-99~\cite{li2025generalized} & arXiv 2025 & 64.27 & 163.88 & 95.90 & 52.00 & 40.00 & 54.24 & 36.67 \\
    GTRS-Dense-V2-99 (SimScale)~\cite{tian2026simscale} & CVPR 2026 & 73.54 & 141.50 & 87.69 & \textbf{69.33} & 50.00 & 64.24 & 43.33 \\
    \midrule
    \multicolumn{9}{l}{\textit{WAM-style methods}} \\
    DriveLaW~\cite{xia2026drivelaw} & CVPR 2026 & 34.68 & 175.50 & 95.27 & 1.00 & 2.50 & 2.12 & 3.33 \\
    DriveVLA-W0~\cite{li2026drivevla} & ICLR 2026 & 45.06 & 256.31 & 62.74 & 26.67 & 7.50 & 33.94 & 37.78 \\
    SimWAM-RL~\cite{zhao2026simwamsimpleworldaction} & arXiv 2026 & 55.41 & 173.08 & 78.62 & 35.67 & 22.50 & 28.48 & 24.44 \\
    SimWAM~\cite{zhao2026simwamsimpleworldaction} & arXiv 2026 & 57.53 & 160.54 & 97.19 & 41.33 & 26.67 & 40.61 & 27.78 \\
    \midrule
    \multicolumn{9}{l}{\textit{Ours}} \\
    Base WAM (4B)$^{\dagger}$ & -- & 43.67 & 171.67 & 92.75 & 17.00 & 15.00 & 16.36 & 6.67 \\
    CLoSe-WAM (4B) & -- & 70.99\gain{+27.3} & 188.84 & 90.65 & 59.33 & 51.67 & 58.48 & 37.78 \\
    \addlinespace[2pt]
    Base WAM (16B)$^{\dagger}$ & -- & 50.05 & 173.02 & 92.48 & 24.00 & 17.50 & 39.09 & 16.67 \\
    CLoSe-WAM (16B) & -- & \textbf{75.78}\gain{+25.7} & 190.19 & 94.28 & 65.67 & \textbf{51.67} & \textbf{64.24} & 43.33 \\
    \bottomrule
  \end{tabular}
\end{table}
\section{Experiments}
\label{sec:experiments}

\subsection{Setup}
\label{sec:setup}

\noindent \textbf{Benchmarks and metrics.} NavSafe~\cite{bao2026navsafeinftybenchmarkingclosedloopdriving} contains 280 closed-loop scenarios that cover 28 event types. The replanning interval is 0.5\,s, and the benchmark's tracking controller executes each plan. We also evaluate on Navhard-CL, a closed-loop benchmark built on the DreamStream~\cite{leng2026dreamstream} generative simulator. There, a physics simulator rolls out each scenario, and a video model renders the camera observations from the simulated state. We use its Navhard-Base set, which contains the 421 scenarios in NAVSIM navhard~\cite{dauner2024navsim}. Our WAMs take several recent frames as input. On this benchmark, we therefore start the video model from the logged frame at the beginning of closed-loop control. This keeps the rendered frames aligned with simulation time. For each benchmark, we report its metrics and compare against methods with results reported on that benchmark. NavSafe results in Table~\ref{tab:main} are averaged over three seeds, except for the base WAMs, which are evaluated using a single seed. All ablations and Navhard-CL evaluations also use a single seed.

\noindent \textbf{Models and training.} We use two base WAMs with 4B and 16B parameters, both Cosmos~3 models~\cite{nvidia2026cosmos} trained on the human logs of NAVSIM navtrain~\cite{dauner2024navsim}. The training simulator is reconstructed from the same logs. These logs do not overlap with those used for the evaluation scenarios of either benchmark. Each of the two slow-loop training rounds (Secs.~\ref{sec:takeover} and~\ref{sec:pairs}) runs for 10k steps. For the 4B model, $\mathcal{D}_{\mathrm{rec}}$ contains 5{,}475 samples from 274 scenes and $\mathcal{D}_{\mathrm{pair}}$ contains 1{,}882 pairs from 101 scenes. The 16B model collects its own drives using the same procedure.

\noindent \textbf{Inference.} The 4B and 16B models generate a plan with one and four denoising steps, respectively. The fast loop fits $g$ over the last $K=4$ valid intervals and uses $m_{\max}=2.5$. An interval is valid if its requested turn is at least $0.5^\circ$, and $g$ is bounded below by $0.3$. CLoSe-WAM (4B) uses one sampled plan per replanning step and starts at $g_0=1$. CLoSe-WAM (16B) averages four sampled plans and starts at $g_0=0.5$. On Navhard-CL, CLoSe-WAM runs without the fast loop.

\subsection{Main Results}
\label{sec:main-results}

\noindent \textbf{NavSafe.} Table~\ref{tab:main} compares CLoSe-WAM with other methods evaluated on NavSafe~\cite{bao2026navsafeinftybenchmarkingclosedloopdriving}. CLoSe-WAM (16B) achieves a driving score (DS) of 75.8, the highest among all methods in the table. The 4B model achieves a DS of 71.0, outperforming the other WAM-style methods. Relative to their respective base WAMs, the 4B and 16B models improve DS by 27.3 and 25.7 points, respectively. The success rate increases from 15.4\% to 55.6\% for the 4B model and from 28.2\% to 60.7\% for the 16B model. The gains therefore hold for both base WAMs.

\noindent \textbf{Navhard-CL.} Table~\ref{tab:navhardcl} reports the results of CLoSe-WAM (16B) on Navhard-CL~\cite{leng2026dreamstream}, where a video model renders the camera observations. Without the fast loop, CLoSe-WAM achieves a DS of 64.6, compared with 62.2 for its base WAM, and ranks first on all three metrics in the table. These results show that CLoSe-WAM also improves over its base WAM on a second closed-loop benchmark.

Fig.~\ref{fig:qualitative} compares the closed-loop driving of the base WAM and CLoSe-WAM in four scenarios. The following subsections analyze closed-loop recovery demonstrations, counterfactual event pairs, and execution calibration on the 4B model.

\begin{table}[t]
  \centering
  \caption{Closed-loop results on the Navhard-Base set of Navhard-CL~\cite{leng2026dreamstream}, with observations rendered by DreamStream.}
  \label{tab:navhardcl}
  \small
  \begin{tabular}{lccc}
    \toprule
    Method & DS\,$\uparrow$ & EPDMS\,$\uparrow$ & RC\,$\uparrow$ \\
    \midrule
    LTF~\cite{dauner2024navsim} & 53.28 & 67.84 & 77.93 \\
    DiffusionDrive~\cite{liao2025diffusiondrive} & 59.68 & 72.98 & 81.37 \\
    DiffusionDriveV2~\cite{zou2025diffusiondrivev2} & 58.35 & 67.52 & 85.48 \\
    DrivoR~\cite{kirby2026driving} & 46.21 & 68.64 & 66.28 \\
    \midrule
    Base WAM (16B) & 62.16 & 73.50 & 85.51 \\
    CLoSe-WAM (16B) & \textbf{64.58} & \textbf{74.81} & \textbf{86.70} \\
    \bottomrule
  \end{tabular}
\end{table}

\definecolor{fgbase}{HTML}{B64342}\definecolor{fgours}{HTML}{0F4D92}\definecolor{fgroad}{HTML}{E7E7E7}\definecolor{fgedge}{HTML}{BDBDBD}\definecolor{fglog}{HTML}{4D4D4D}
\newlength{\camw}\newlength{\camh}\newlength{\camgap}\newlength{\lblw}\newlength{\mapsep}\newlength{\mapw}
\newcommand{\camtag}[2]{%
  \makebox[0pt][r]{\raisebox{\dimexpr\camh-\height\relax}[0pt][0pt]{\makebox[\camw][l]{{\setlength{\fboxsep}{1.6pt}\colorbox{#1}{\textcolor{white}{\scriptsize #2}}}}}}}
\newcommand{\camtime}[1]{\makebox[\camw]{\scriptsize #1\,s}}
\newcommand{\maplegend}{%
  \textcolor{fglog}{\rule[0.5ex]{3.2pt}{0.9pt}\hspace{2pt}\rule[0.5ex]{3.2pt}{0.9pt}\hspace{2pt}\rule[0.5ex]{3.2pt}{0.9pt}}\hspace{3pt}Human log\hspace{9pt}%
  {\setlength{\fboxsep}{0pt}\setlength{\fboxrule}{0.5pt}\fcolorbox{fgedge}{fgroad}{\rule{0pt}{4.2pt}\rule{8pt}{0pt}}}\hspace{3pt}Drivable area}

\begin{figure}[t]
  \centering
  \setlength{\camw}{0.1725\textwidth}\setlength{\camh}{0.5\camw}\setlength{\camgap}{0.003\textwidth}\setlength{\lblw}{0.0175\textwidth}\setlength{\mapsep}{0.008\textwidth}
  \setlength{\mapw}{\dimexpr\textwidth-\lblw-4\camw-3\camgap-\mapsep\relax}
  \begin{minipage}[b]{\dimexpr\lblw+4\camw+3\camgap\relax}\offinterlineskip
    \hspace*{\lblw}\camtime{1.0}\hspace{\camgap}\camtime{2.8}\hspace{\camgap}\camtime{4.6}\hspace{\camgap}\camtime{6.4}\par\vspace{2pt}
  \parbox[b][\camh][c]{\lblw}{\centering\rotatebox{90}{\fontsize{6}{7}\selectfont\textcolor{fgbase}{Base WAM}}}%
  \includegraphics[width=\camw,height=\camh]{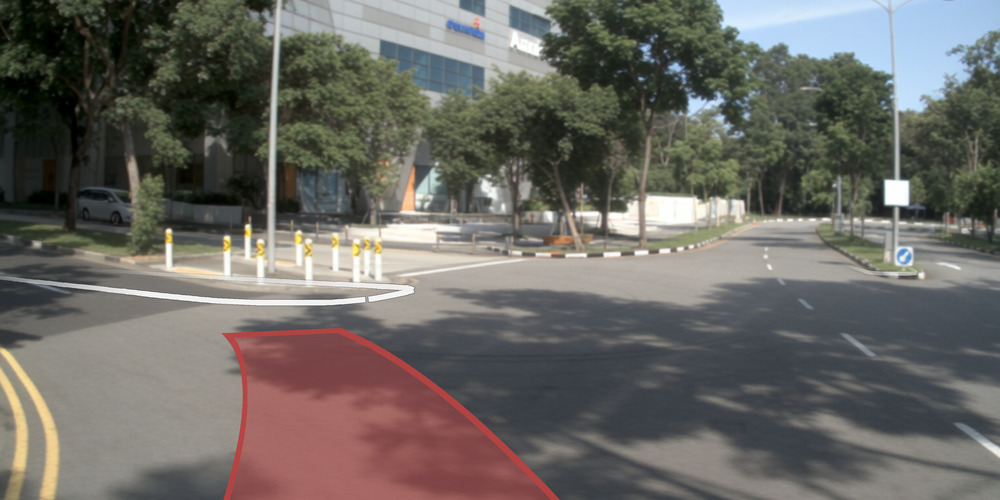}\hspace{\camgap}\includegraphics[width=\camw,height=\camh]{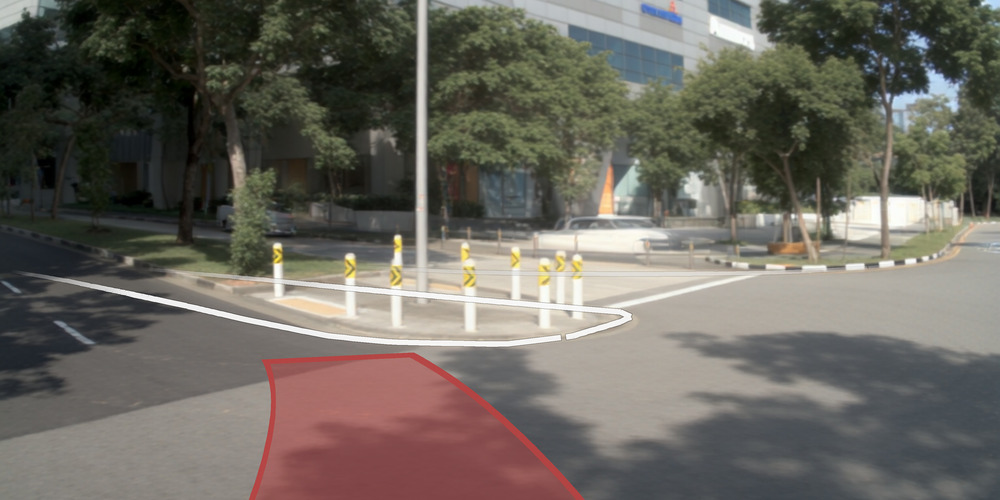}\hspace{\camgap}\includegraphics[width=\camw,height=\camh]{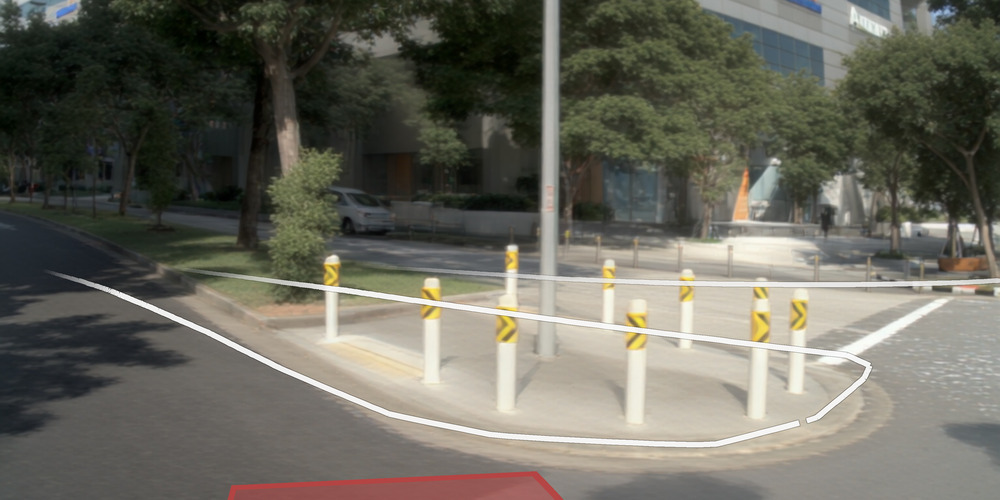}\hspace{\camgap}%
  {\setlength{\fboxsep}{0pt}\setlength{\fboxrule}{0.9pt}\raisebox{\fboxrule}{\fcolorbox{fgbase}{white}{\includegraphics[width=\dimexpr\camw-1.8pt\relax,height=\dimexpr\camh-1.8pt\relax]{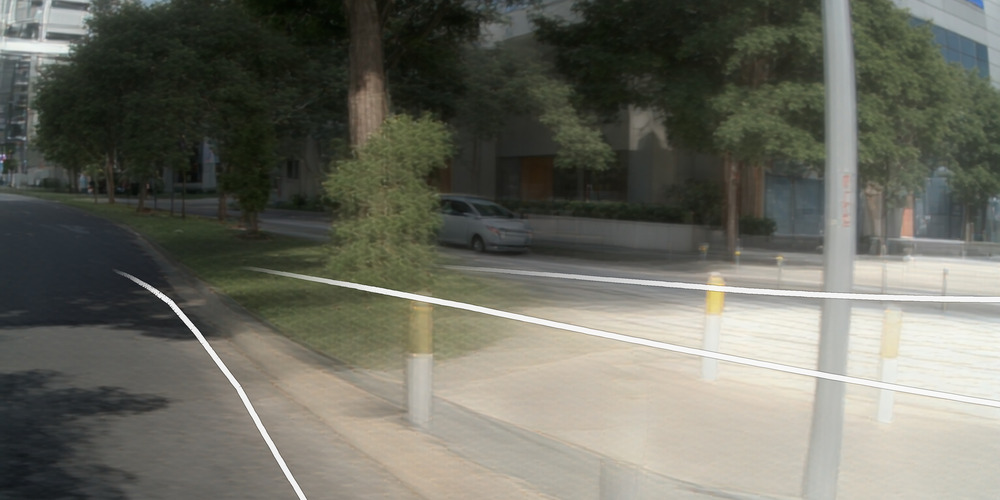}}}}\camtag{fgbase}{Off road}\par\vspace{\camgap}
  \parbox[b][\camh][c]{\lblw}{\centering\rotatebox{90}{\fontsize{6}{7}\selectfont\textcolor{fgours}{CLoSe-WAM}}}%
  \includegraphics[width=\camw,height=\camh]{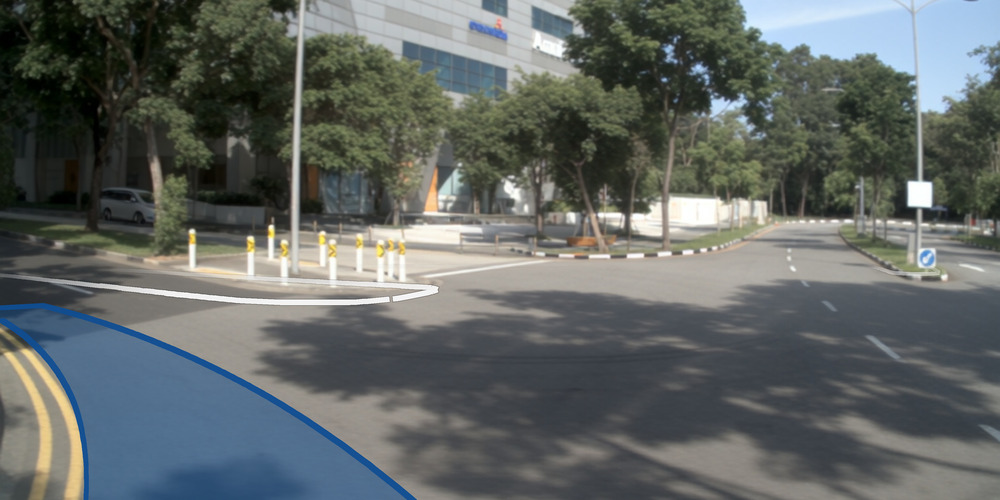}\hspace{\camgap}\includegraphics[width=\camw,height=\camh]{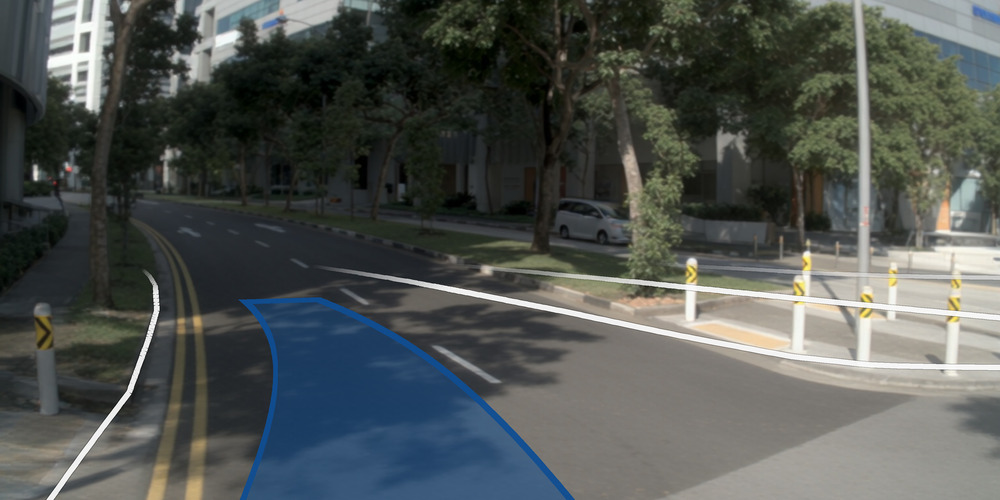}\hspace{\camgap}\includegraphics[width=\camw,height=\camh]{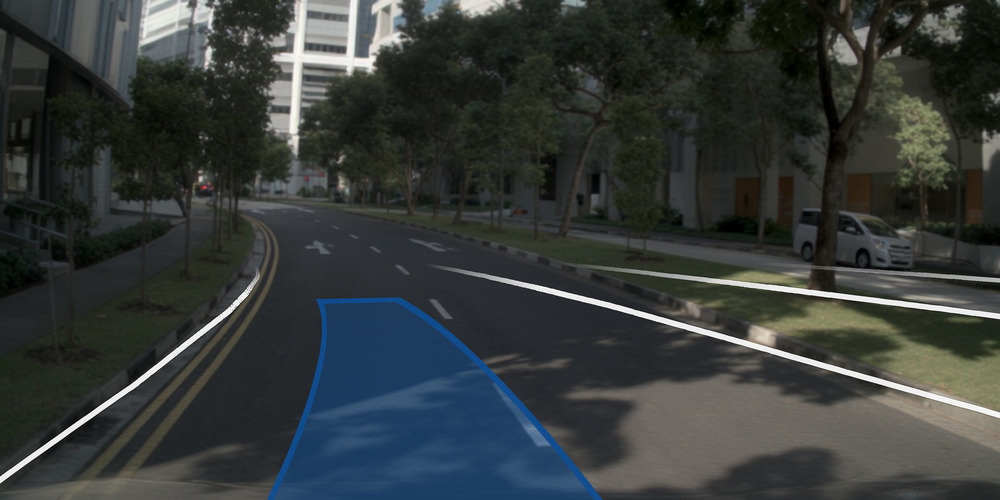}\hspace{\camgap}%
  {\setlength{\fboxsep}{0pt}\setlength{\fboxrule}{0.9pt}\raisebox{\fboxrule}{\fcolorbox{fgours}{white}{\includegraphics[width=\dimexpr\camw-1.8pt\relax,height=\dimexpr\camh-1.8pt\relax]{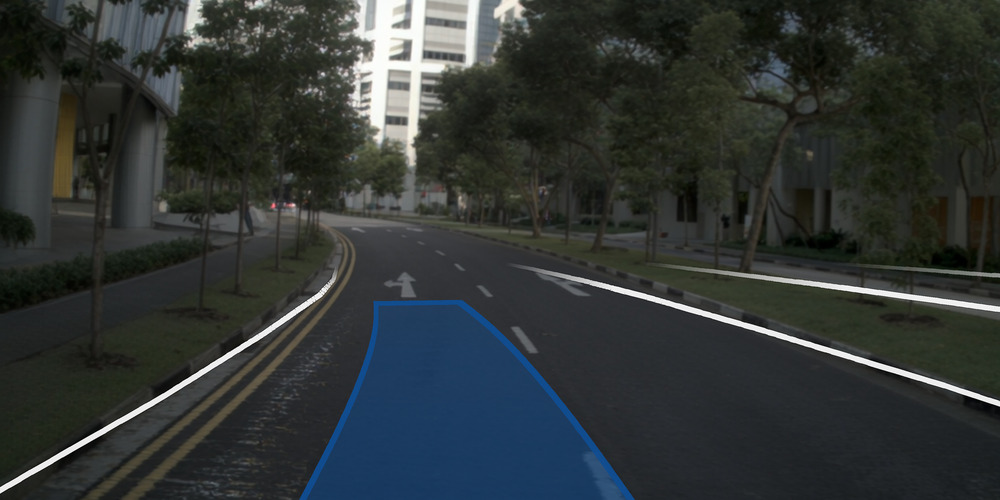}}}}\camtag{fgours}{On road}
  \end{minipage}\hspace{\mapsep}%
  \begin{minipage}[b]{\mapw}\offinterlineskip
    \hfill{\scriptsize \maplegend}\par\vspace{2pt}
    \includegraphics[width=\mapw]{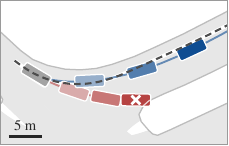}
  \end{minipage}\par\vspace{5pt}
  \begin{minipage}[b]{\dimexpr\lblw+4\camw+3\camgap\relax}\offinterlineskip
    \hspace*{\lblw}\camtime{0.8}\hspace{\camgap}\camtime{2.8}\hspace{\camgap}\camtime{4.8}\hspace{\camgap}\camtime{6.8}\par\vspace{2pt}
  \parbox[b][\camh][c]{\lblw}{\centering\rotatebox{90}{\fontsize{6}{7}\selectfont\textcolor{fgbase}{Base WAM}}}%
  \includegraphics[width=\camw,height=\camh]{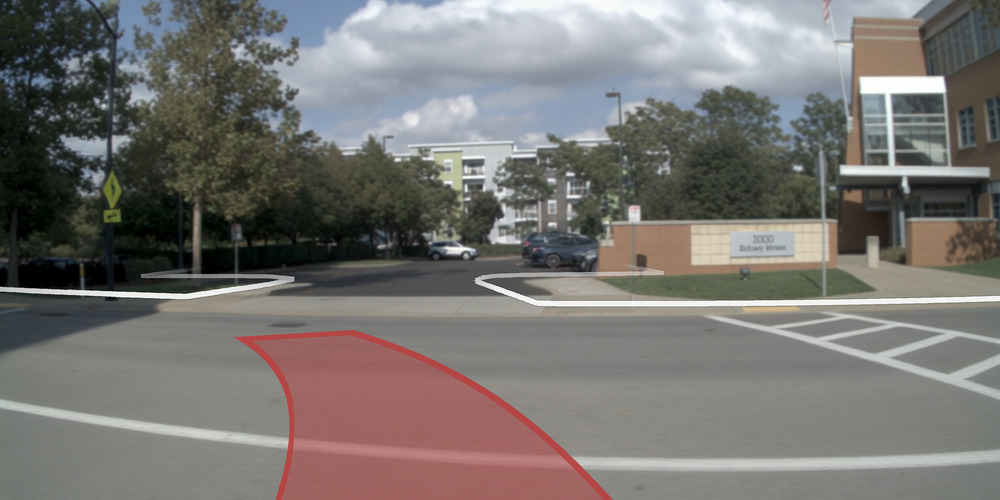}\hspace{\camgap}\includegraphics[width=\camw,height=\camh]{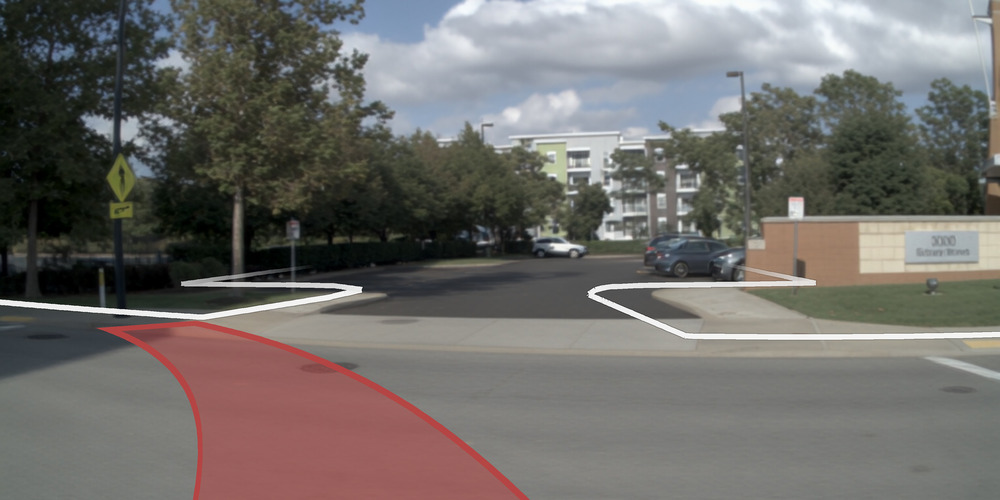}\hspace{\camgap}\includegraphics[width=\camw,height=\camh]{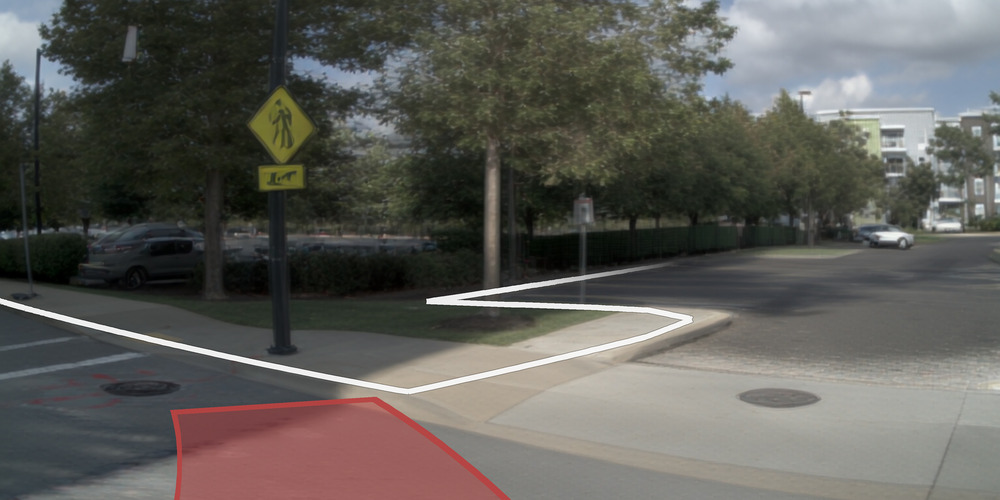}\hspace{\camgap}%
  {\setlength{\fboxsep}{0pt}\setlength{\fboxrule}{0.9pt}\raisebox{\fboxrule}{\fcolorbox{fgbase}{white}{\includegraphics[width=\dimexpr\camw-1.8pt\relax,height=\dimexpr\camh-1.8pt\relax]{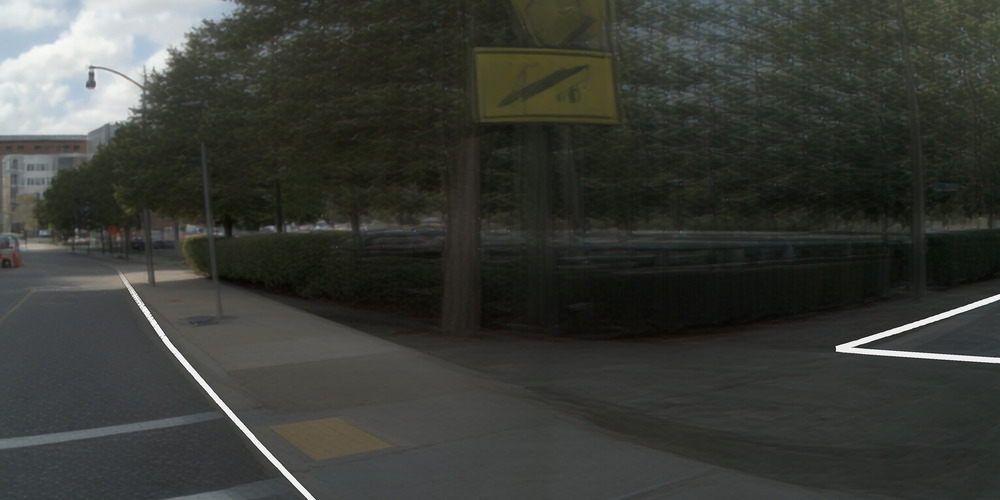}}}}\camtag{fgbase}{Off road}\par\vspace{\camgap}
  \parbox[b][\camh][c]{\lblw}{\centering\rotatebox{90}{\fontsize{6}{7}\selectfont\textcolor{fgours}{CLoSe-WAM}}}%
  \includegraphics[width=\camw,height=\camh]{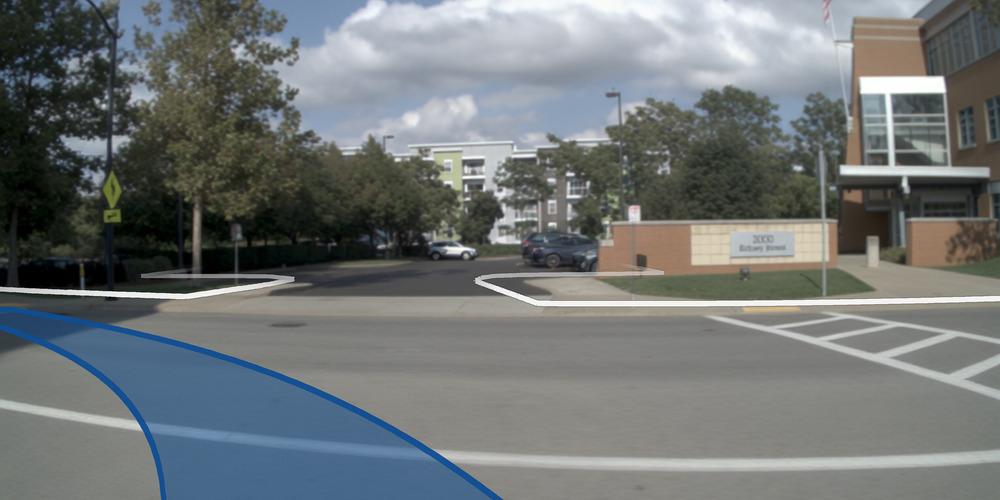}\hspace{\camgap}\includegraphics[width=\camw,height=\camh]{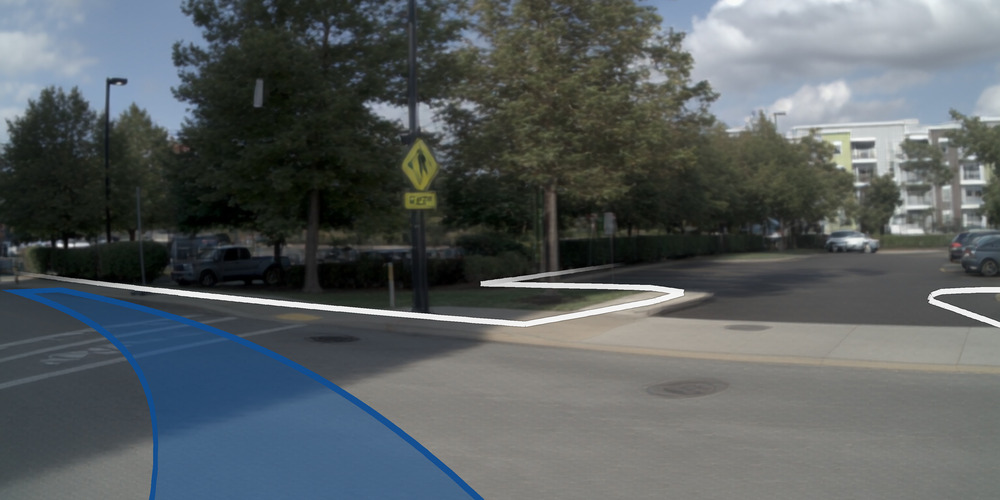}\hspace{\camgap}\includegraphics[width=\camw,height=\camh]{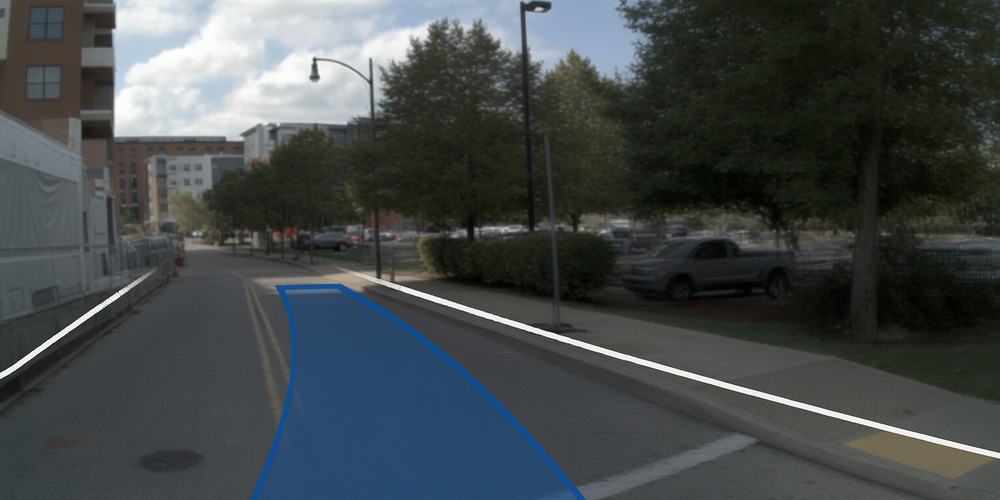}\hspace{\camgap}%
  {\setlength{\fboxsep}{0pt}\setlength{\fboxrule}{0.9pt}\raisebox{\fboxrule}{\fcolorbox{fgours}{white}{\includegraphics[width=\dimexpr\camw-1.8pt\relax,height=\dimexpr\camh-1.8pt\relax]{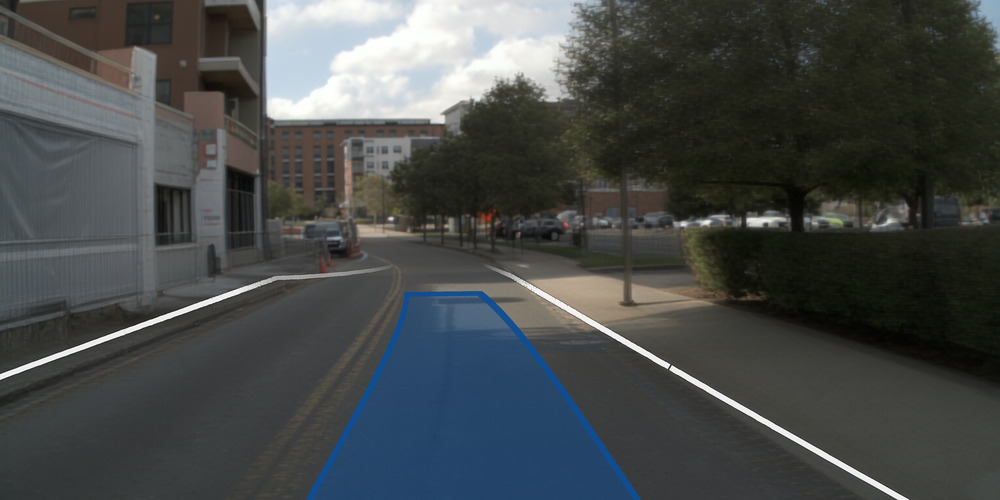}}}}\camtag{fgours}{On road}
  \end{minipage}\hspace{\mapsep}%
  \begin{minipage}[b]{\mapw}\offinterlineskip
    \hfill{\scriptsize }\par\vspace{2pt}
    \includegraphics[width=\mapw]{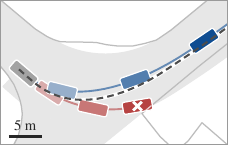}
  \end{minipage}\par\vspace{5pt}
  \begin{minipage}[b]{\dimexpr\lblw+4\camw+3\camgap\relax}\offinterlineskip
    \hspace*{\lblw}\camtime{0.8}\hspace{\camgap}\camtime{2.6}\hspace{\camgap}\camtime{4.4}\hspace{\camgap}\camtime{6.2}\par\vspace{2pt}
  \parbox[b][\camh][c]{\lblw}{\centering\rotatebox{90}{\fontsize{6}{7}\selectfont\textcolor{fgbase}{Base WAM}}}%
  \includegraphics[width=\camw,height=\camh]{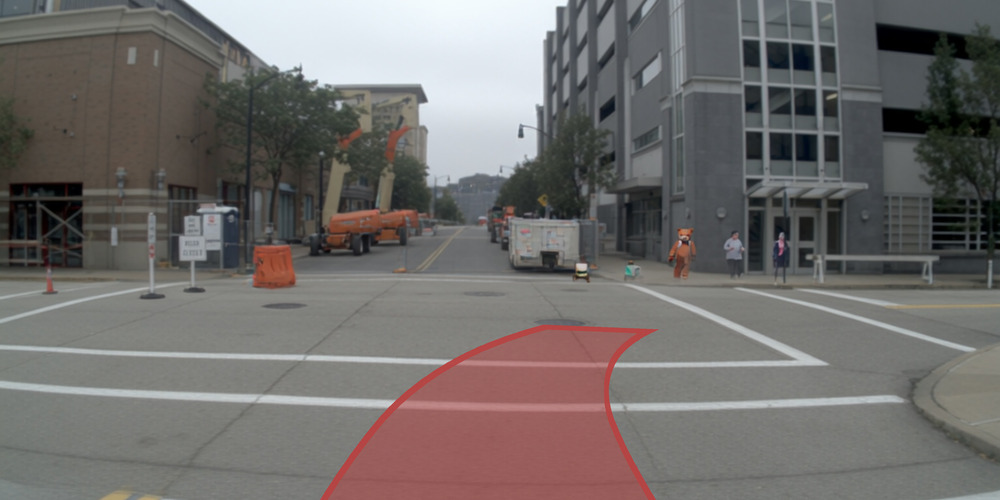}\hspace{\camgap}\includegraphics[width=\camw,height=\camh]{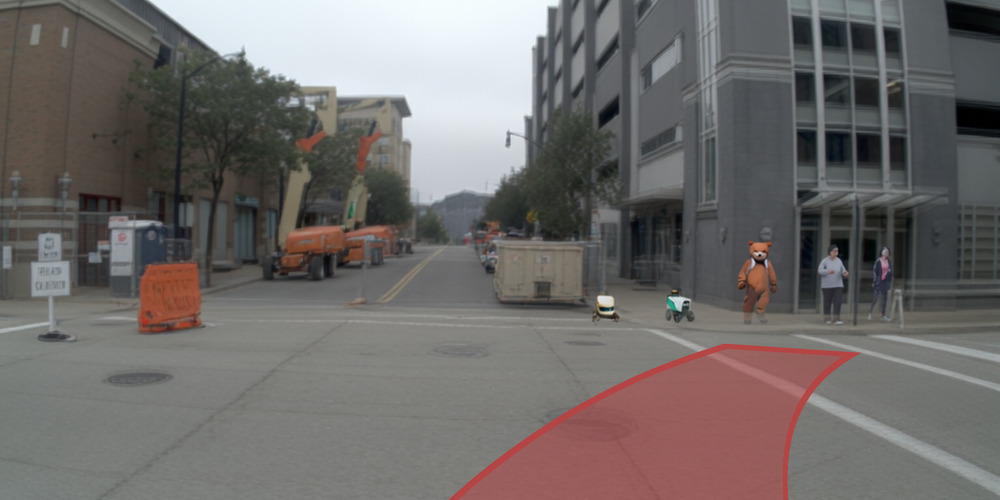}\hspace{\camgap}\includegraphics[width=\camw,height=\camh]{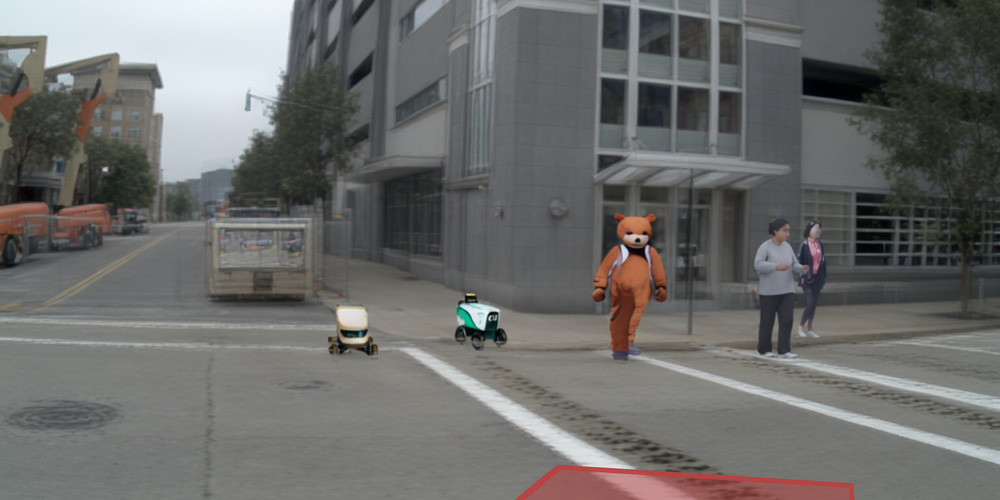}\hspace{\camgap}%
  {\setlength{\fboxsep}{0pt}\setlength{\fboxrule}{0.9pt}\raisebox{\fboxrule}{\fcolorbox{fgbase}{white}{\includegraphics[width=\dimexpr\camw-1.8pt\relax,height=\dimexpr\camh-1.8pt\relax]{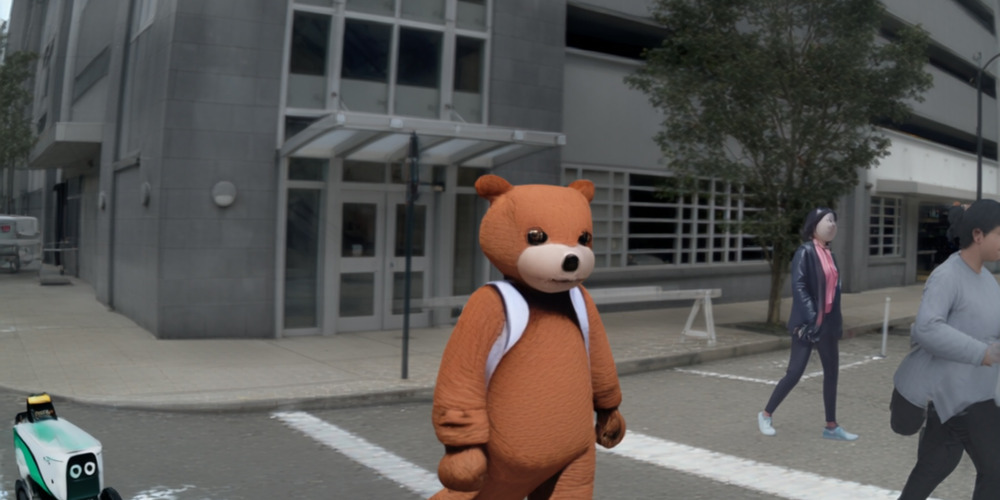}}}}\camtag{fgbase}{Collision}\par\vspace{\camgap}
  \parbox[b][\camh][c]{\lblw}{\centering\rotatebox{90}{\fontsize{6}{7}\selectfont\textcolor{fgours}{CLoSe-WAM}}}%
  \includegraphics[width=\camw,height=\camh]{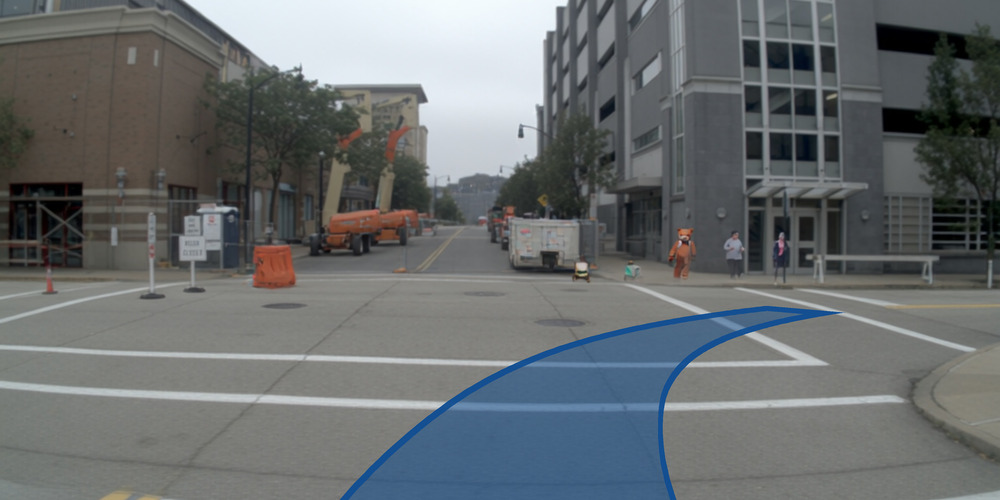}\hspace{\camgap}\includegraphics[width=\camw,height=\camh]{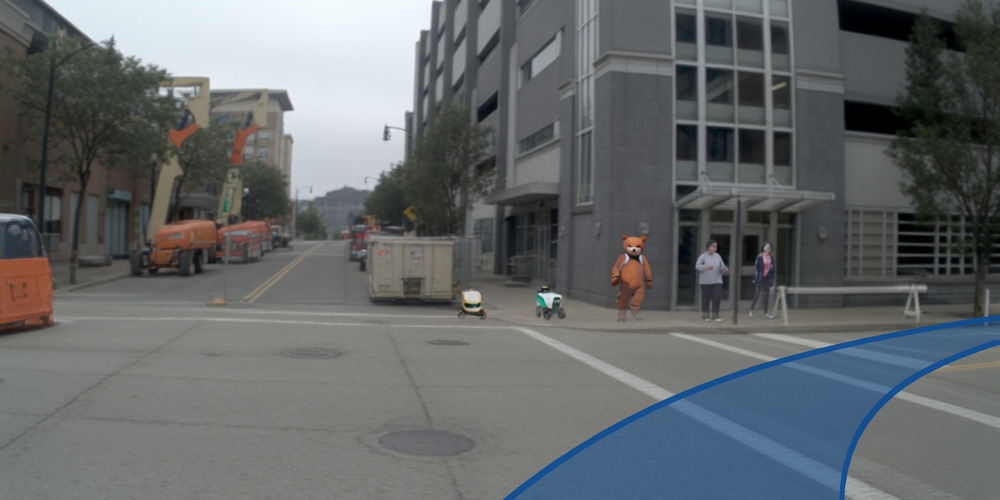}\hspace{\camgap}\includegraphics[width=\camw,height=\camh]{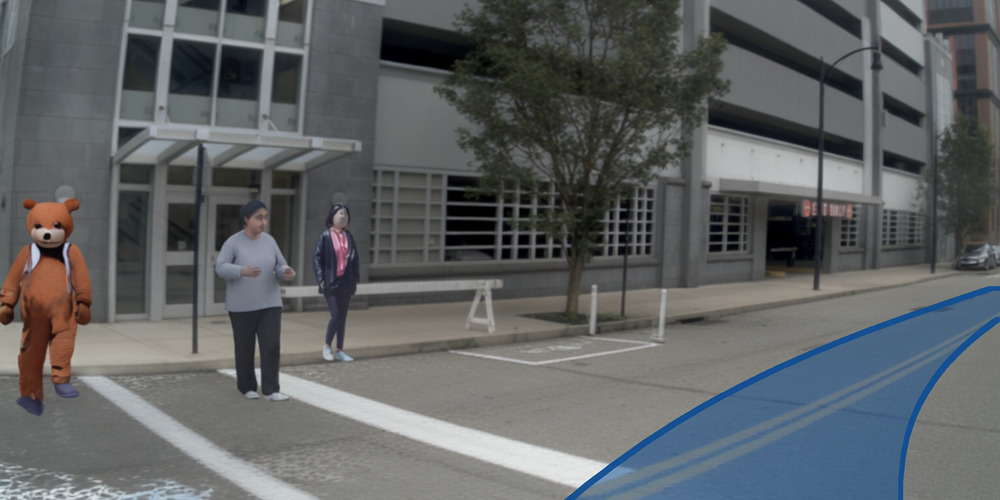}\hspace{\camgap}%
  {\setlength{\fboxsep}{0pt}\setlength{\fboxrule}{0.9pt}\raisebox{\fboxrule}{\fcolorbox{fgours}{white}{\includegraphics[width=\dimexpr\camw-1.8pt\relax,height=\dimexpr\camh-1.8pt\relax]{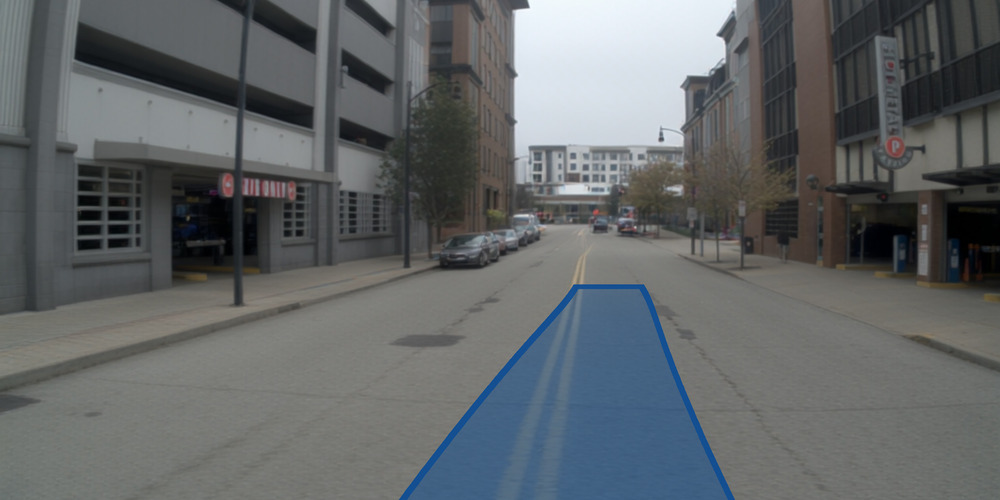}}}}\camtag{fgours}{No collision}
  \end{minipage}\hspace{\mapsep}%
  \begin{minipage}[b]{\mapw}\offinterlineskip
    \hfill{\scriptsize }\par\vspace{2pt}
    \includegraphics[width=\mapw]{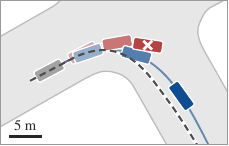}
  \end{minipage}\par\vspace{5pt}
  \begin{minipage}[b]{\dimexpr\lblw+4\camw+3\camgap\relax}\offinterlineskip
    \hspace*{\lblw}\camtime{0.8}\hspace{\camgap}\camtime{2.3}\hspace{\camgap}\camtime{3.8}\hspace{\camgap}\camtime{5.3}\par\vspace{2pt}
  \parbox[b][\camh][c]{\lblw}{\centering\rotatebox{90}{\fontsize{6}{7}\selectfont\textcolor{fgbase}{Base WAM}}}%
  \includegraphics[width=\camw,height=\camh]{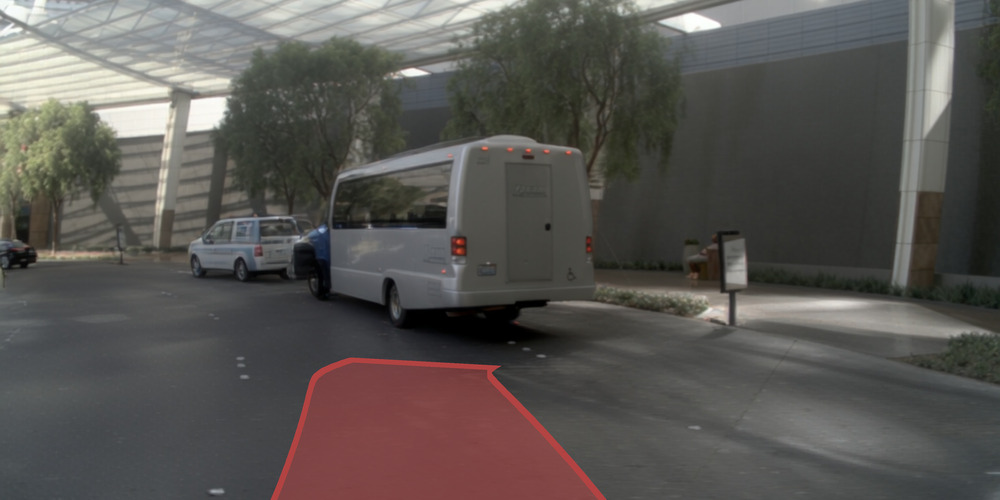}\hspace{\camgap}\includegraphics[width=\camw,height=\camh]{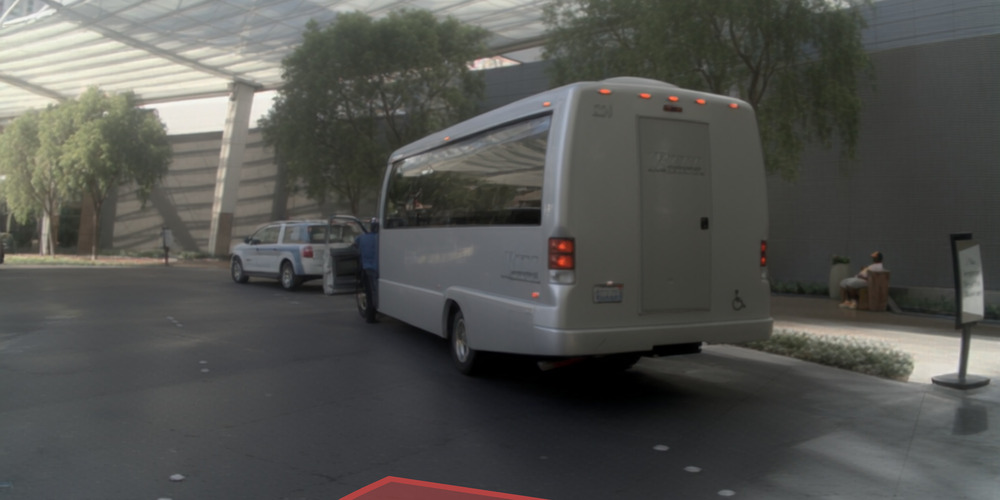}\hspace{\camgap}\includegraphics[width=\camw,height=\camh]{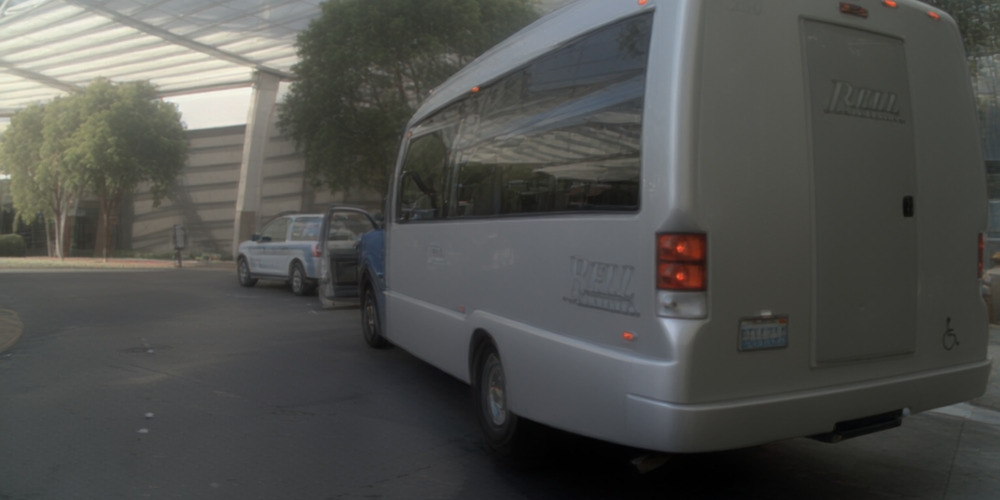}\hspace{\camgap}%
  {\setlength{\fboxsep}{0pt}\setlength{\fboxrule}{0.9pt}\raisebox{\fboxrule}{\fcolorbox{fgbase}{white}{\includegraphics[width=\dimexpr\camw-1.8pt\relax,height=\dimexpr\camh-1.8pt\relax]{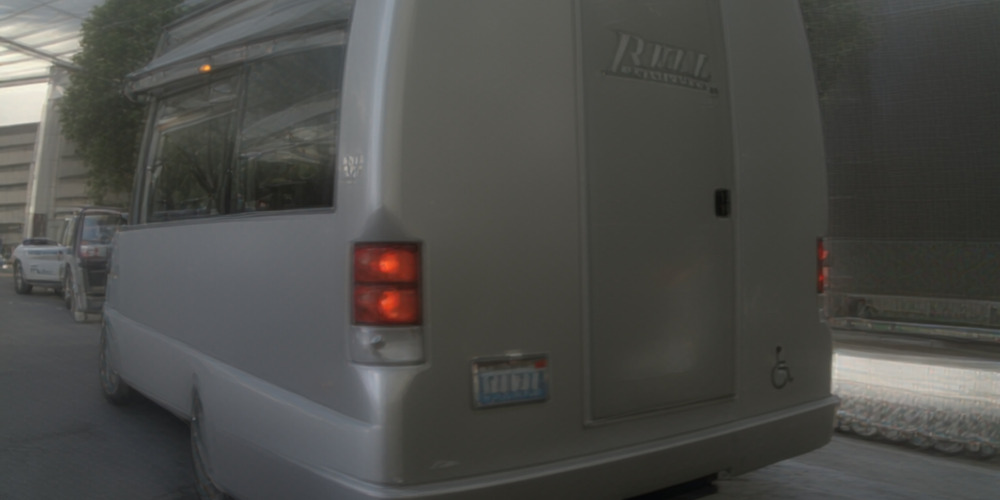}}}}\camtag{fgbase}{Collision}\par\vspace{\camgap}
  \parbox[b][\camh][c]{\lblw}{\centering\rotatebox{90}{\fontsize{6}{7}\selectfont\textcolor{fgours}{CLoSe-WAM}}}%
  \includegraphics[width=\camw,height=\camh]{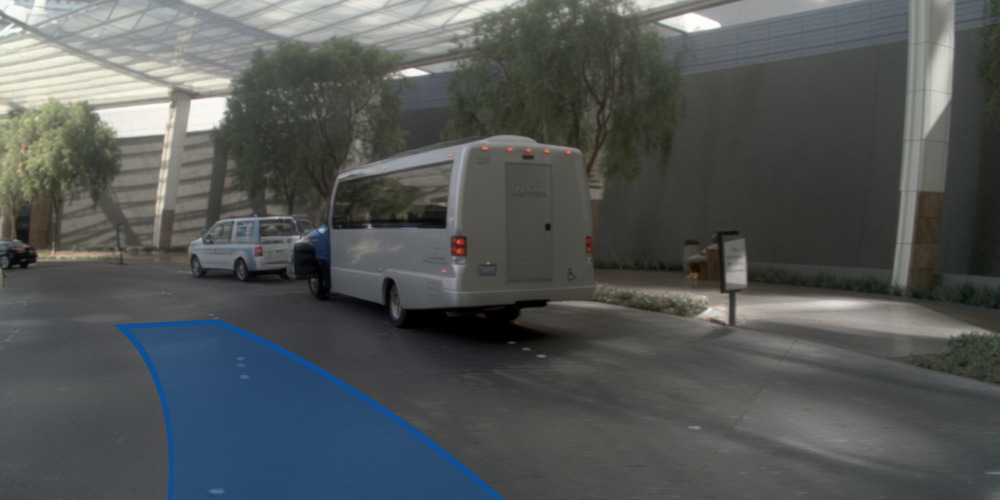}\hspace{\camgap}\includegraphics[width=\camw,height=\camh]{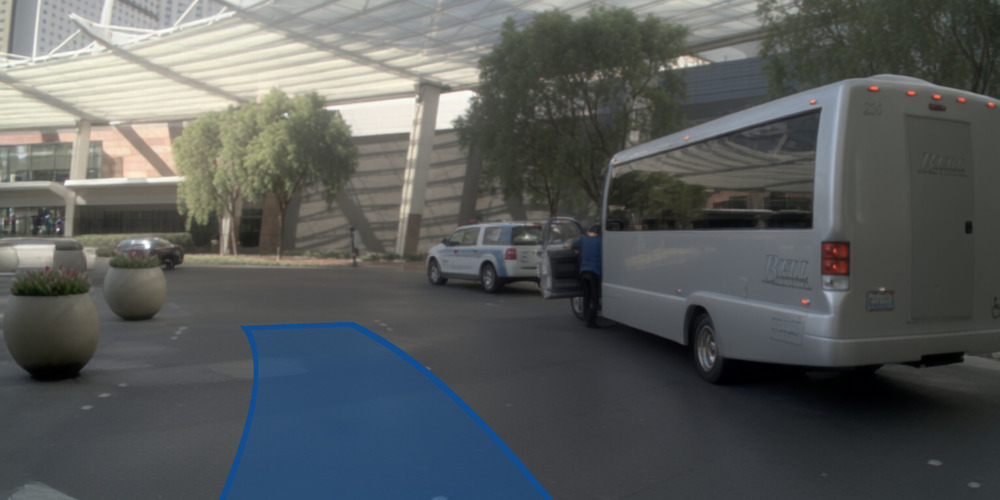}\hspace{\camgap}\includegraphics[width=\camw,height=\camh]{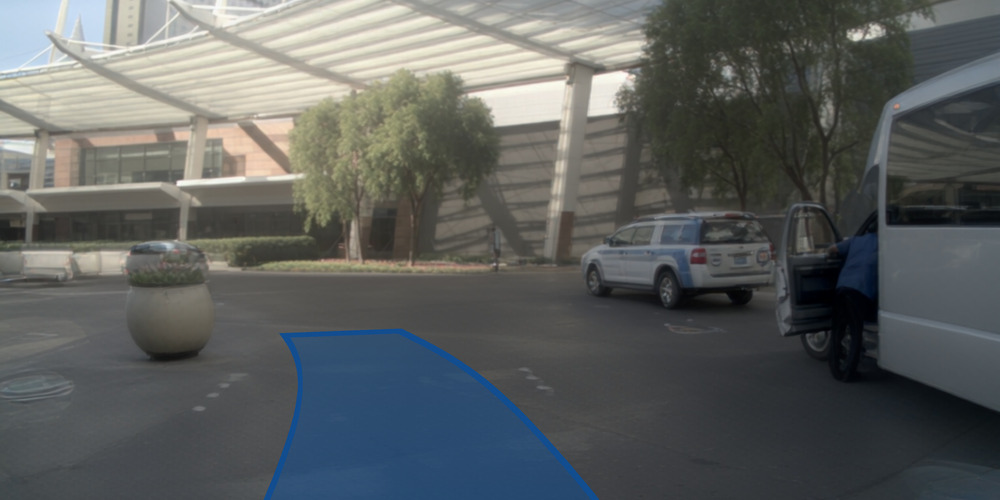}\hspace{\camgap}%
  {\setlength{\fboxsep}{0pt}\setlength{\fboxrule}{0.9pt}\raisebox{\fboxrule}{\fcolorbox{fgours}{white}{\includegraphics[width=\dimexpr\camw-1.8pt\relax,height=\dimexpr\camh-1.8pt\relax]{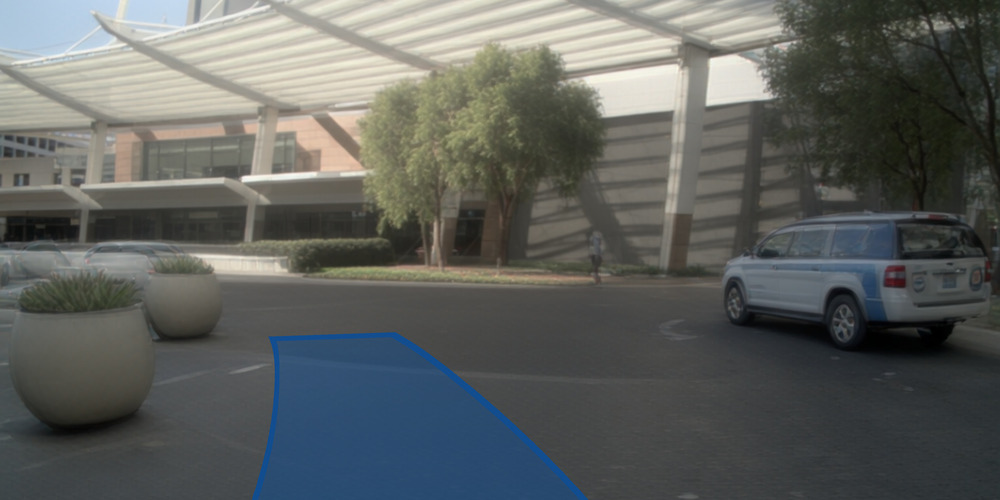}}}}\camtag{fgours}{No collision}
  \end{minipage}\hspace{\mapsep}%
  \begin{minipage}[b]{\mapw}\offinterlineskip
    \hfill{\scriptsize }\par\vspace{2pt}
    \includegraphics[width=\mapw]{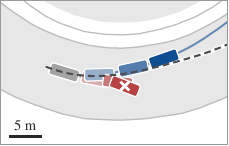}
  \end{minipage}
  \caption{Closed-loop driving of the base WAM and CLoSe-WAM (16B) in four NavSafe scenarios. Left: front-camera frames of both drives at the same times; the ribbon is the path driven in the following 4\,s and the white line is the road edge. Right: the vehicle poses at these times on the map; the cross marks where the drive of the base WAM ends.}
  \label{fig:qualitative}
\end{figure}

\subsection{Ablation on Closed-Loop Recovery Demonstrations}
\label{sec:exp-takeover}

We compare four 4B models that differ only in the simulated data used in the first training round: the closed-loop recovery demonstrations $\mathcal{D}_{\mathrm{rec}}$ and three alternatives. The first, teacher-driven episodes only, retains the 1{,}629 samples of $\mathcal{D}_{\mathrm{rec}}$ from episodes driven entirely by the teacher ($t_h=0$), in which the WAM never drives. The second, fixed offline recovery data, replaces $\mathcal{D}_{\mathrm{rec}}$ with 44{,}866 recovery samples from SimScale~\cite{tian2026simscale}. These samples are synthesized before training from perturbations around the logged trajectories and do not depend on the WAM. The third, plan supervision only, retains the target plans of $\mathcal{D}_{\mathrm{rec}}$ but removes its target videos. All models are evaluated without execution calibration, which we analyze in Sec.~\ref{sec:exp-calibration}.

Table~\ref{tab:takeover} shows that training on closed-loop recovery demonstrations raises the DS of the base WAM from 43.7 to 55.5 and its SR from 15.4\% to 37.1\%. With teacher-driven episodes only, the model achieves a DS of 42.6, close to that of the base WAM, although the simulator and teacher remain unchanged. Fixed offline recovery data similarly yield a DS of 41.7, despite using about eight times as many samples as $\mathcal{D}_{\mathrm{rec}}$. The gain therefore comes from demonstrations at the states the WAM reaches when it drives by itself. With plan supervision only, the DS drops to 52.5 and the SR to 32.1\%, showing that the target videos of the recovery demonstrations also contribute to the gains.

\begin{figure}[t]
  \centering
  \includegraphics{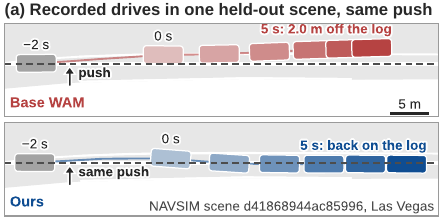}\hfill\includegraphics{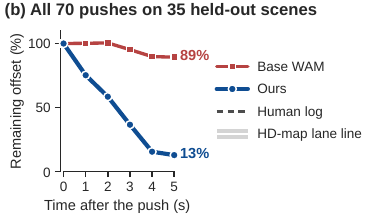}
  \caption{Response to the same lateral push, for the base WAM and for the WAM trained on closed-loop recovery demonstrations (ours). (a) Poses recorded in one held-out NAVSIM scene (token in the panel), drawn to scale once per second on the lane lines of the HD map; the road is straightened along the human log. (b) Median share of the offset caused by the push that remains, over all held-out scenes.}
  \label{fig:takeover}
\end{figure}

Fig.~\ref{fig:takeover} evaluates recovery from lateral perturbations. In each of 35 held-out scenes, we shift the WAM's plans sideways for two seconds as in Sec.~\ref{sec:takeover}, once to the left and once to the right. The push moves the vehicle about 1.1\,m off its path, and we let it continue driving after the push ends. In the scene shown in Fig.~\ref{fig:takeover}(a), the base WAM is 1.2\,m off the human log when the push ends and 2.0\,m off five seconds later. The WAM trained on closed-loop recovery demonstrations already steers against the same push while it is applied and returns to the log within two seconds. Fig.~\ref{fig:takeover}(b) reports how much of the offset remains across all 70 pushes, measured relative to a drive of the same model in the same scene without the push. Five seconds after the push, the median remaining offset is 89\% for the base WAM and 13\% for the WAM trained on the demonstrations.

\begin{table}[t]
  \setlength{\parskip}{0pt}
  \begin{minipage}[b]{0.405\textwidth}
    \caption{Driving score and success rate on NavSafe with different training data in the first training round, evaluated without execution calibration.\strut}
    \label{tab:takeover}
  \end{minipage}\hfill
  \begin{minipage}[b]{0.55\textwidth}
    \caption{Driving score on the three NavSafe sets for inserted actors with different event data in the second training round.\strut}
    \label{tab:pairs}
  \end{minipage}\par\nointerlineskip
  \begin{minipage}[t]{0.405\textwidth}
    \centering
    \small
    \setlength{\tabcolsep}{3pt}
    \begin{tabular}[t]{@{}lcc@{}}
      \toprule
      Training data & DS\,$\uparrow$ & SR\,$\uparrow$ \\
      \midrule
      None (base WAM) & 43.7 & 15.4 \\
      Teacher-driven episodes only & 42.6 & 14.3 \\
      Fixed offline recovery data & 41.7 & 12.5 \\
      Plan supervision only & 52.5 & 32.1 \\
      \begin{tabular}[t]{@{}l@{}}Closed-loop recovery\\demonstrations (ours)\end{tabular} & \textbf{55.5} & \textbf{37.1} \\
      \bottomrule
    \end{tabular}
  \end{minipage}\hfill
  \begin{minipage}[t]{0.55\textwidth}
    \centering
    \small
    \setlength{\tabcolsep}{3pt}
    \begin{tabular}[t]{@{}lccc@{}}
      \toprule
      & \multicolumn{3}{c}{DS\,$\uparrow$} \\
      \cmidrule(lr){2-4}
      Training data & event & no event & intervened \\
      \midrule
      No event data & 44.8 & 67.7 & 42.2 \\
      Events without twin scenes & 45.3 & 68.8 & 44.7 \\
      Events with twin scenes (ours) & \textbf{53.0} & \textbf{71.5} & \textbf{46.4} \\
      \bottomrule
    \end{tabular}
  \end{minipage}
\end{table}

\subsection{Ablation on Counterfactual Event Pairs}
\label{sec:exp-pairs}

We compare three 4B models that differ only in the event data of the second training round: no event data, the event scenes without their twin scenes, and the event scenes with their twin scenes, that is, the counterfactual event pairs. All three also train on the human logs and $\mathcal{D}_{\mathrm{rec}}$, which contain driving without events. All three are evaluated with execution calibration, on all three sets that NavSafe~\cite{bao2026navsafeinftybenchmarkingclosedloopdriving} provides for inserted actors. The first two are the event and no-event variants of its state-perturbation set, in which a road user ahead of the ego vehicle either performs an event (it brakes, cuts in, or crosses the route) or is present without acting. The third consists of its intervened scenarios, the scenarios of the benchmark in which NavSafe inserts actors or objects that are absent from the log.

Table~\ref{tab:pairs} shows that training on counterfactual event pairs raises the DS on all three sets, most clearly when the event occurs (44.8 to 53.0). Training on the same event scenes without their twin scenes leaves this score at 45.3, close to the model without event data. The twin scenes are therefore what makes the event data effective.

We further compare the plans on 805 held-out pairs, which use the training scenes with different event parameters or a different selected vehicle. Trained on the event scenes without their twin scenes, the WAM also slows down when the selected vehicle continues its original behavior. In 34\% of the twin samples, it plans more than 5\,m less travel over the next four seconds than the teacher drives, compared with 2\% for the WAM trained on counterfactual event pairs.

\begin{figure}[t]
  \centering
  \includegraphics{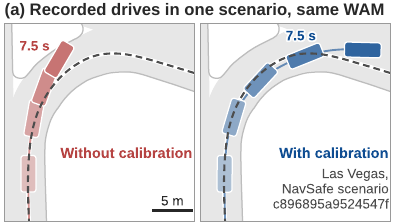}\hfill\includegraphics{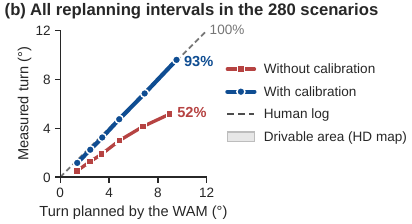}
  \caption{Turning of the same WAM without and with execution calibration. (a) Poses recorded in one NavSafe scenario (token in the panel), drawn to scale every two seconds on the drivable area of the HD map, with the human log; the drive without calibration ends at the labeled time. (b) Median measured turn versus the turn planned by the WAM before scaling, over all replanning intervals. The percentages give the median share of the planned turn completed for intervals with a planned turn of at least $1^{\circ}$.}
  \label{fig:calibration}
\end{figure}

\subsection{Ablation on Execution Calibration}
\label{sec:exp-calibration}

\begin{table}[t]
  \centering
  \caption{Results on NavSafe without (w/o) and with (w/) execution calibration, and their difference ($\Delta$), for a single seed: driving score, median share of the planned turn that is completed, as in Fig.~\ref{fig:calibration}(b), and number of the 280 drives that end because the vehicle leaves the drivable area. The calibration is applied at deployment without retraining.}
  \label{tab:calibration}
  \small
  \setlength{\tabcolsep}{4pt}
  \begin{tabular}{@{}lccr@{\hspace{14pt}}ccr@{\hspace{14pt}}ccr@{}}
    \toprule
    & \multicolumn{3}{c@{\hspace{14pt}}}{DS\,$\uparrow$} & \multicolumn{3}{@{}c@{\hspace{14pt}}}{Turn completed (\%)\,$\uparrow$} & \multicolumn{3}{@{}c@{}}{Off-road drives\,$\downarrow$} \\
    \cmidrule(lr{14pt}){2-4}\cmidrule(r{14pt}){5-7}\cmidrule{8-10}
    Planner & w/o & w/ & \multicolumn{1}{c@{\hspace{14pt}}}{$\Delta$} & \makebox[24.5pt]{w/o} & \makebox[24.5pt]{w/} & \multicolumn{1}{c@{\hspace{14pt}}}{$\Delta$} & \makebox[14pt]{w/o} & \makebox[14pt]{w/} & \multicolumn{1}{c@{}}{$\Delta$} \\
    \midrule
    \multicolumn{10}{@{}l}{\textit{Our WAM (4B)}} \\
    Base WAM & 43.7 & 47.7 & \textbf{+4.0} & 47 & \phantom{0}95 & \textbf{+48} & 180 & 162 & \textbf{$\boldsymbol{-}$18} \\
    \quad + closed-loop recovery demonstrations & 55.5 & 72.4 & \textbf{+16.9} & 54 & \phantom{0}94 & \textbf{+40} & 117 & \phantom{0}67 & \textbf{$\boldsymbol{-}$50} \\
    \quad + counterfactual event pairs & 58.4 & 72.7 & \textbf{+14.3} & 52 & \phantom{0}93 & \textbf{+41} & 108 & \phantom{0}49 & \textbf{$\boldsymbol{-}$59} \\
    \midrule
    \multicolumn{10}{@{}l}{\textit{Other planners}} \\
    LTF~\cite{dauner2024navsim} & 51.5 & 56.5 & \textbf{+5.0} & 63 & \phantom{0}99 & \textbf{+36} & 112 & \phantom{0}90 & \textbf{$\boldsymbol{-}$22} \\
    DrivoR~\cite{kirby2026driving} & 62.8 & 69.3 & \textbf{+6.5} & 65 & \phantom{0}98 & \textbf{+33} & \phantom{0}78 & \phantom{0}35 & \textbf{$\boldsymbol{-}$43} \\
    SparseDriveV2~\cite{sun2026sparsedrivev2} & 61.4 & 74.6 & \textbf{+13.2} & 61 & 101 & \textbf{+40} & \phantom{0}74 & \phantom{0}32 & \textbf{$\boldsymbol{-}$42} \\
SimWAM~\cite{zhao2026simwamsimpleworldaction} & 55.6 & 69.8 & \textbf{+14.2} & 53 & \phantom{0}93 & \textbf{+40} & 109 & \phantom{0}53 & \textbf{$\boldsymbol{-}$56} \\
    \bottomrule
  \end{tabular}
\end{table}

\begin{figure}[!b]
  \centering
  \includegraphics[width=\linewidth]{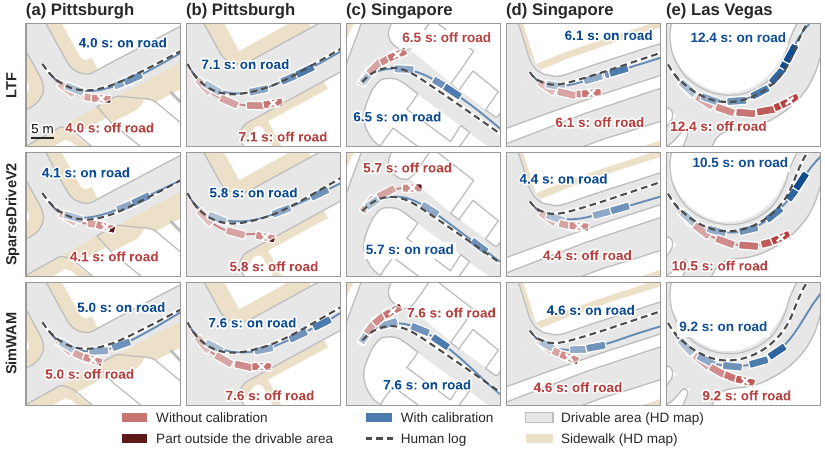}
  \caption{Execution calibration applied to LTF, SparseDriveV2, and SimWAM in five NavSafe scenarios (columns). Each map shows vehicle poses recorded every two seconds without and with calibration, drawn to scale on the HD map alongside the human log. Without calibration, the drive ends when the vehicle leaves the drivable area (white cross). Dark red marks the part of the vehicle outside the drivable area. The labels show the same time since the planner took control in both drives. With calibration, all fifteen drives reach the goal.}
  \label{fig:calibration-planners}
\end{figure}

We evaluate each planner of Table~\ref{tab:calibration} on NavSafe with and without execution calibration. The first three are the 4B WAMs of the preceding ablations: the base WAM, the WAM trained on closed-loop recovery demonstrations, and the WAM trained in addition on counterfactual event pairs. With calibration, the third is CLoSe-WAM (4B); its DS is 72.7 for the seed of the ablations and 71.0 on average over the three seeds of Table~\ref{tab:main}. The others are LTF~\cite{dauner2024navsim}, DrivoR~\cite{kirby2026driving}, SparseDriveV2~\cite{sun2026sparsedrivev2}, and SimWAM~\cite{zhao2026simwamsimpleworldaction}. For these we use the released weights and apply the calibration to their waypoints without retraining. All planners use the calibration settings of CLoSe-WAM (4B) in Sec.~\ref{sec:setup}.

Fig.~\ref{fig:calibration} shows how execution calibration changes the turning of the WAM trained with both rounds of the slow loop. Both drives in Fig.~\ref{fig:calibration}(a) start from the same state of a NavSafe scenario with a right turn at an intersection. Without calibration, the vehicle turns less than the WAM plans, drifts to the outside of the turn, and leaves the road 7.5\,s after the WAM takes control. With calibration, it completes the turn. Fig.~\ref{fig:calibration}(b) compares the measured turn of every replanning interval in the 280 scenarios with the turn planned by the WAM before scaling. Without calibration, the vehicle completes 52\% of the planned turn, the median over the intervals with a planned turn of at least $1^{\circ}$. With calibration, it completes 93\%, and the number of drives that end because the vehicle leaves the drivable area falls from 108 to 49.

Table~\ref{tab:calibration} shows that execution calibration raises the DS of all three WAMs, by 4.0 points for the base WAM and by 16.9 and 14.3 points after the first and after both rounds of the slow loop. The turning of the base WAM is restored to the same degree, from 47\% to 95\% of the planned turn, but 162 of its 280 drives still end because the vehicle leaves the drivable area, compared with 180 without calibration. Calibration makes the vehicle complete the planned turn, so its gain depends on whether the plan is appropriate, which is the task of the slow loop. Without calibration, the other planners also complete only 53\% to 65\% of the planned turn. Applied to LTF, DrivoR, SparseDriveV2, and SimWAM, the same calibration raises the DS by 5.0, 6.5, 13.2, and 14.2 points, so it also applies to planners that were not trained with the slow loop. Fig.~\ref{fig:calibration-planners} shows how calibration changes the paths of LTF, SparseDriveV2, and SimWAM in five NavSafe scenarios.

\section{Conclusion}
\label{sec:conclusion}

CLoSe-WAM uses feedback from a WAM's own driving to improve both its plans and their execution. During training, the slow loop uses closed-loop recovery demonstrations and counterfactual event pairs to supervise both the trajectory and the future video. At deployment, the fast loop calibrates each new plan using recent heading changes. On NavSafe, our 16B model achieves a mean driving score of 75.8 across three seeds, the highest among the methods we compare. It also improves over its base WAM on Navhard-CL.

Our ablations show that recovery demonstrations are most effective when they start from states the WAM reaches on its own. Pairing each event with a drive through the same scene without the event helps the WAM learn when to respond. Execution calibration yields the largest gains once the WAM has learned to recover. It also improves the driving scores of four other waypoint planners by 5.0 to 14.2 points without retraining.

\bibliographystyle{plainnat}
\bibliography{references}

\end{document}